\documentclass[11pt, logo, onecolumn, copyright, colorlinks=true, allcolors=blue]{nvidiatechreport}
\usepackage{etoolbox}
\usepackage{url}
\usepackage{graphicx} 
\usepackage{subcaption,ragged2e}
\usepackage[round]{natbib}
\usepackage{placeins}
\usepackage[most]{tcolorbox}
\usepackage{tabularx, booktabs, graphicx, array}
\newcolumntype{Y}{>{\centering\arraybackslash}p{0.75cm}}   
\IfFileExists{ulem.sty}{\usepackage[normalem]{ulem}}{}
\usepackage[utf8]{inputenc} 
\usepackage[T1]{fontenc}    
\usepackage{tikz}
\usepackage{pgf-pie}
\usepackage{enumitem}
\usetikzlibrary{positioning}
\usetikzlibrary{calc}
\usepackage{array}
\usepackage{booktabs}
\usepackage{wrapfig}
\usepackage{caption} 
\usepackage{listings}
\usepackage{adjustbox}
\usepackage{footnote}
\usepackage{multirow}
\usepackage{amsmath}
\usepackage{amsfonts}
\IfFileExists{breakcites.sty}{\usepackage{breakcites}}{}
\usepackage{blindtext}
\usepackage{svg}
\usepackage{graphicx} 
\usepackage{xcolor}
\usepackage{float}
\usepackage{needspace}
\usepackage{makecell}
\usepackage{colortbl}
\usepackage{stfloats}
\usepackage{graphicx}
\usepackage{booktabs}

\usepackage{xcolor}

\definecolor{morandiSage}{HTML}{9CAF9B}   
\definecolor{morandiMist}{HTML}{F3F1EC}   
\definecolor{morandiInk}{HTML}{5C5B57}    
\definecolor{morandiRose}{HTML}{C9A9A6}   
\definecolor{morandiSlate}{HTML}{8A9BA8}  

\newtcolorbox[use counter=casestudy]{casestudy}[2][]{%
  enhanced,
  breakable,
  frame hidden,
  boxrule=0pt,
  colback=morandiMist,
  borderline west={2.5pt}{0pt}{morandiSage},
  arc=0pt,
  left=12pt, right=12pt, top=10pt, bottom=10pt,
  detach title,
  before upper={%
    {\sffamily\small\color{morandiInk}%
     \textsc{Case Study~\thetcbcounter}\\[2pt]
     \textbf{#2}\par}%
    \vspace{6pt}%
  },
  #1
}

\setlist[itemize]{topsep=1pt,itemsep=1pt}
\setlist[enumerate]{topsep=1pt,itemsep=1pt}
\usepackage{xparse}
\RenewDocumentCommand{\paragraph}{s o m}{%
  \par\medskip\noindent\textbf{#3}\quad\ignorespaces
}

\date{}
\usepackage{wrapfig}
\usepackage{enumitem} 
\definecolor{myblue}{RGB}{0, 90, 170}       
\definecolor{myred}{HTML}{C0392B}           
\usepackage{xcolor}
\usepackage{booktabs}

\newcommand{\bench}{\textsc{DejaVuBench}\xspace}
\usepackage{hyperref}
\usepackage{url}
\usepackage{multirow}
\usepackage{graphicx}
\usepackage{booktabs}   
\usepackage{tabularx}   
\usepackage{array}      
\usepackage{pifont}     

\newcommand{\yes}{\ding{51}}
\newcommand{\no}{\ding{55}}

\title{DejaVuBench: Do Agents Learn from Experience over Ultra-Long Horizons?}

\author{
  Dongyang Fan\textsuperscript{1,2,\(\dagger\)},
  Alex Gronskiy\textsuperscript{1},
  JP Vasseur\textsuperscript{1},
  Besmira Nushi\textsuperscript{1} \\
  \textsuperscript{1}NVIDIA \quad
  \textsuperscript{2}EPFL 
}

\begin{document}

\begin{abstract}

We present a large-scale study of agentic memory on \bench{}, our new benchmark
of six ultra-long-horizon task suites spanning data science, financial and API
workflows, operational ticketing, algorithmic optimization, and software
engineering. We evaluate two forms of experience transfer: \textbf{continual
learning} across streams of related tasks that process 6--35M new tokens per
run (far exceeding a 1M-token context window), with mid-stream policy
changes and irrelevant interruptions; and \textbf{self-improvement} through
repeated attempts at the same task. We compare in-context learning against
external memory systems across nine frontier and open-weight models. Our
findings are sobering. \textbf{The memory mechanisms that we evaluated are unreliable for long-running
task streams}: success rates vary widely across seeds, as differences in retained lessons lead to persistent performance gaps across runs. External memory reduces exploration cost but does not consistently improve task success. And \textbf{memory-based
self-improvement is not guaranteed}: retaining experience does not
consistently outperform independent sampling, and its benefits depend on model
capability and on the detail and frequency of verifier feedback.
\end{abstract}

\maketitle

\section{Introduction}

Agentic memory is a persistent information layer that lets AI agents store, retrieve, and reason over information across sessions and interactions~\citep{xu2026mem}. It serves two purposes: supporting long-horizon execution when accumulated experience exceeds the context window, and enabling experience to be reused across separate sessions. Meeting these purposes requires more than retaining information. Agents must select relevant lessons, transfer them to new problems, revise outdated knowledge, and use past failures to guide later attempts, which ties memory closely to continual learning~\citep{hu2026continuallearningmovesmemory}.

\begin{figure}[b!]
    \centering
\includegraphics[width=\linewidth]{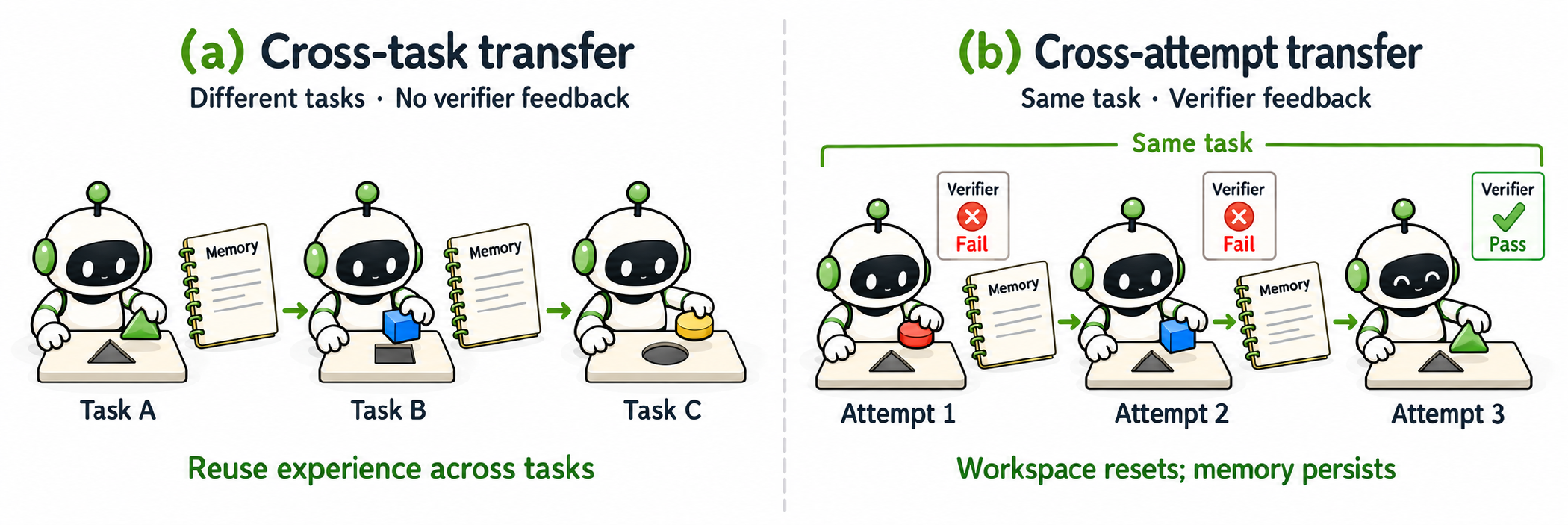}
    \caption{An illustration of \bench{}'s two evaluation settings. Cross-task transfer evaluates experience reuse through memory across a stream of different tasks. Cross-attempt transfer evaluates experience reuse across repeated attempts at the same task, with verifier feedback guiding subsequent attempts.}
    \label{fig:diagram}
\end{figure} 

\begin{figure}[h!]
    \centering
\includegraphics[width=.9\linewidth]{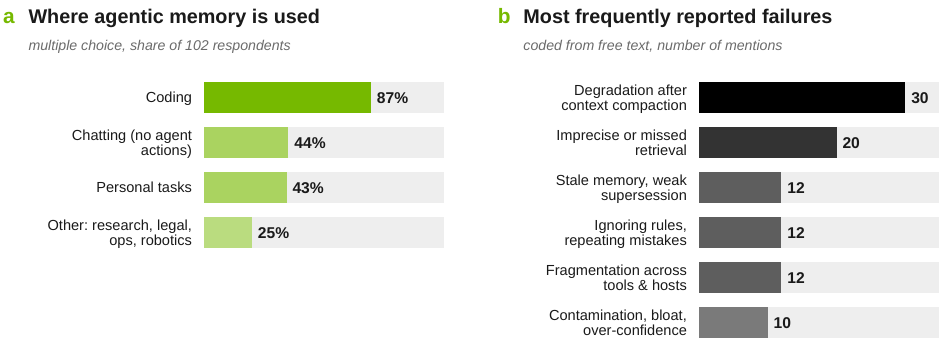}
    \caption{Results from an agentic memory usage survey at NVIDIA (answers recorded between July and August 2026). Note that the survey comes from a single organization, so we treat it as motivation rather than as a representative sample.}
    \label{fig:survey-res}
\end{figure}

Existing benchmarks do not test these capabilities in realistic workflows. Conversational-memory benchmarks mainly measure recall of facts from long dialogue histories~\citep{maharana2024evaluating,wu2024longmemeval}, while interactive benchmarks operate over horizons short enough to fit within a single session~\citep{he2026memoryarena,asawa2026continual}. Neither asks an agent to carry lessons beyond context limit in an interactive setting, to maintain memory hygiene against interruptions, or to learn from its own failures. We fill this gap with \bench{}, a benchmark of 6 long-horizon task suites that span data science, financial services, and software engineering. It combines tasks adapted from existing benchmarks with two new task suites (PolicyDesk and APIArch) that probe memory requirements prior work does not target. The design is informed by a survey of 102 experienced users of AI agents at NVIDIA on agentic memory usage (Figure~\ref{fig:survey-res}), whose reported failures motivate three major design choices: task streams long enough to exceed the context window by a wide margin, environment changes that make memories stale, and learning from one’s own past failures.

\textbf{Evaluation settings and desiderata.}
With these scenarios in mind, we evaluate memory in two settings. In \textbf{cross-task} setting, agents receive a sequence of related tasks with persistent memory across sessions and are instructed to record reusable experience; we additionally introduce task environment policy changes and noise tasks to test memory hygiene. We compare external memory against an in-context baseline in which the agent relies on its own context and compaction. In \textbf{cross-attempt}, agents keep attempting on the same task over and over again, with memory notes persistent between the attempts. The goal is to test if agents can distill lessons from their own failures and improve over successive attempts. We organize our characterization of a good memory system around the following desiderata.

\begin{itemize}[nosep, leftmargin=1em]
\item \textbf{Token efficiency}. Memory should reduce redundant exploration, lowering token cost without reducing task success.
\item \textbf{Memory reliability.} A reliable memory system should support robust task performance across runs, even when the wording or organization of stored notes differs. We therefore examine variation in task outcomes alongside the consistency and validity of the lessons agents retain, as consistency alone is insufficient: a system may repeatedly store and apply the same incorrect lesson.
\item \textbf{Memory hygiene.} Memory should not make an agent worse than having no memory. Agents must revise or discard memories invalidated by environment changes, and must not generalize one-off exceptions. We test this with mid-stream policy changes and interleaved scoped exceptions.
\item \textbf{Iterative improvement.} Memory should preserve useful experience across attempts, enabling the agent to build on prior progress and reflect on unsuccessful approaches. Retained experience should inform subsequent decisions, helping the agent refine its strategy and avoid repeating earlier mistakes.
\end{itemize}

\textbf{Contributions.} We summarize our contributions in three folds:
\begin{enumerate}[nosep,label=(\roman*)]
    \item \textbf{Benchmark.} We introduce \bench{}, 6 task suites that
    evaluate online memory, built and revised as the agent works, at a scale
    where in-context learning alone cannot hold the history.

    \item \textbf{Memory audit.} We audit over 10k memory read and write
    events from agent traces with an LLM judge, classifying each as helpful,
    neutral, or harmful and characterizing what agents store, what they
    retrieve, and which memories cause failures.

    \item \textbf{Evaluation.} We evaluate 9 frontier and open-weight
    models with in-context carryover, an agent-managed file store, and Mem0,
    revealing a tension between efficient experience reuse and reliable task
    execution:
  \begin{itemize}[nosep, leftmargin=1em]
        \item \emph{Memory makes outcomes path-dependent.} Pass rates vary
        across seeds with standard deviations of up to 41 points, versus at
        most 5 without memory.
        \item \emph{Efficiency does not imply success.} External memory can reduce repeated exploration, but its effects on task success is rather inconsistent: task pass rates vary substantially across models, tasks, and seeds. 
        \item \emph{Memory reuse is unvalidated.} Agents store task-specific or
        incorrect conclusions and reapply them without checking whether they
        still hold. In-context carryover shows the same failure, so reliable
        reuse requires more than a different storage backend.
        \item \emph{Self-improvement is conditional.} Cross-attempt experience reuse improves performance selectively, with gains depending on model capability and feedback granularity.
    \end{itemize}
\end{enumerate}

\section{Related Work}

\textbf{Memory Benchmarks.}
Early memory benchmarks \citep{maharana2024evaluating,wu2024longmemeval,tavakoli2026beyond} are built on conversational dialogue and primarily test whether a system can recall facts from long histories. As semantic retrieval has improved, these benchmarks have begun to saturate. A second line of work extends memory evaluation to agentic settings~\citep{wu2026longmemevalv2evaluatinglongtermagent,hu2026evaluating}: pre-collected agent trajectories are replayed as sessions, and question--answer pairs probe whether the memory system has extracted the relevant experience. Evaluation nonetheless remains recall-based, since the agent never acts on what it has remembered. More recently, production-oriented benchmarks~\citep{liu2026statebench,rathi2026dolphinbenchmappingparetofrontier,letta2026frontiermemoryv1} add an explicit agent phase in which memory must guide actions. They, however, separate memory generation from memory use. This departs from real deployments, where memory is curated and revised continuously as the agent works. MemoryArena~\citep{he2026memoryarena} and Continual Learning Bench (CL-Bench, \cite{asawa2026continual}) do evaluate memory generation and retrieval in an online setting. However, MemoryArena’s task descriptions are underspecified, while CL-Bench evaluates memory alongside informative feedback. These designs make it difficult to isolate the benefits of persistent memory. Both benchmarks also use relatively short task sequences, limiting their assessment of sustained experience reuse over longer horizons. A summarization table comparing all benchmarks is available at Table~\ref{tab:benchmark_comparison}.

\textbf{Test-time continual learning.} Continual learning is the ability to keep learning from new experience during deployment, without forgetting what one already knew and without retraining from scratch. Equipping an agent with external memory at test time sidesteps the catastrophic forgetting caused by weight updates, while also expanding the solver’s knowledge base to support long-range continual learning~\citep{jia2025the}. Existing methods reuse executable skills~\citep{wang2023voyageropenendedembodiedagent}, insights and demonstrations~\citep{zhao2024expel}, workflows~\citep{wang2025agent}, and evolving strategy memories~\citep{suzgun2026dynamic,zhang2026agentic,ouyang2026reasoningbank}. Recent studies expose retrieval-induced interference~\citep{hu2026continuallearningmovesmemory}, sensitivity to cross-task reuse opportunities~\citep{shu2026agentcl}, and limited advantages over full-context in-context learning~\citep{asawa2026continual}. Motivated by these findings, \bench{} evaluates whether agents benefit from accumulated experience in long-horizon workflows while avoiding interference across tasks.

\textbf{Test-time self-improvement.} Besides weights update, better scaffolding and memory is another path to recursive self improvement (RSI)~\citep{chen2026selfimprovingmemory, yu2026selfimprovementmemoryenablescontinual}. Several recent systems explore this direction. Memento~\citep{zhou2025mementofinetuningllmagents} accumulates a case bank of past trajectories and learns a retrieval policy over it; RSIAgent~\citep{zhu2026rsiagentautonomousexplorationrecursive} populates memory through active broad-then-deep exploration of new environments; Recuris~\citep{yu2026recuris} adds validation-gated, component-level patches to a skill memory for long-horizon tasks; and AutoMem~\citep{wu2026automem} searches over the memory architecture itself via text-gradient optimization. However, each of these methods demonstrate self-improvement on their own selected tasks without characterizing the limits of memory-based RSI. Under what conditions does memory enable self-improvement, and how far can such improvement go? This work systematically investigates these questions.
\section{Benchmark design}

To evaluate memory transfer, we select or curate tasks that share \emph{transferable knowledge}: information acquired while solving one task or attempt that reduces the cost of solving another. What counts as transferable differs between the cross-task and cross-attempt settings, so we specify selection criteria for each.

\textbf{Cross-task transfer.} Tasks should share underlying knowledge while differing in task-specific details, so that an agent with memory can reuse what it learned rather than rediscover it. Transferable knowledge here takes two forms. The first is a shared environment: tasks set in the same codebase, API, or data schema let an agent amortize exploration costs (locating relevant files, learning tool semantics, understanding conventions) across tasks. The second is recurring skills: procedures such as a data-cleaning routine or a debugging strategy that apply, with minor adaptation, to structurally similar problems. The differing details are what make the evaluation meaningful; tasks that are too similar reward rote replay rather than transfer. 

\textbf{Cross-attempt transfer.} Here the agent revisits the same task, so the relevant knowledge is what earlier attempts revealed about the task itself. Suitable tasks have four properties: 1) They admit multiple plausible approaches, so a failed attempt eliminates one path without exhausting the space. 2) They have meaningful difficulty, so the first attempt is unlikely to succeed and there is room to improve. 3) They have a verifiable outcome, which means the task can be iteratively optimized. 4) They have diagnosable failure, so an unsuccessful attempt yields an interpretable signal about what went wrong, which the agent can carry forward. Tasks lacking any of these properties reduce cross-attempt memory to either blind retries or trivial repetition.

\subsection{Task Suite}

\subsubsection{Cross-task transfer}
Following the aforementioned criteria, we curate a sequence of tasks within a shared execution environment, ensuring that knowledge of the environment and execution procedures can be reused across tasks. For the 2 newly generated benchmarks, we detail the task construction in Appendix~\ref{app: task-construction}.

\textbf{DABStep (447 tasks):} Agents answer analytical questions over 7 shared data files, reusing dataset knowledge and analytical procedures while performing question-specific computations~\citep{egg2025dabstepdataagentbenchmark}. The original dataset has 450, but we exclude \texttt{dabstep-2521}, \texttt{dabstep-2522}, and \texttt{dabstep-2566} because their expected answers are empty, so their graders reward an empty answer file, which can reward non-attempt.

\textbf{PolicyDesk (1,000 tasks):} We construct a synthetic benchmark simulating a SaaS company's customer-support and back-office operations through a Python SDK, \texttt{deskops}. The benchmark comprises 900 operational tickets and 100 unrelated interruption tasks. Agents receive task instructions and an API reference, but must infer undocumented policies and operational constraints by interacting with the SDK and inspecting the resulting system state. We introduce policy changes at predefined points in the ordered task sequence, requiring agents to discover the updated rules through API outcomes and adapt previously learned procedures.

\textbf{APIArch (500 tasks):} We construct a synthetic benchmark of financial operations through the HTTP API of a simulated company, LedgerCo. The benchmark comprises 400 core tasks and 100 interleaved noise tasks. Agents receive business goals and an API reference, but must infer capability-specific behavior by inspecting records and interacting with the service. Task stream follows an ordered curriculum, which progresses from discovering skills to combining more and more skills in solving tasks. APIArch tests whether agents can reuse and combine previously learned procedures across independent business environments.

\subsubsection{Cross-attempt transfer}

Following the aforementioned criteria, we curate tasks from existing challenging coding benchmarks that support automated outcome verification and provide diagnostic signals through compiler errors, execution logs, or test outputs. The 3 benchmarks are selected from easy to hard based on their public leaderboard scores and task horizon.

 \textbf{SWE-Bench-Verified-Hard (SBV-Hard):} We use the hard subset of SWE-Bench-Verified~\citep{jimenez2024swebench,openai2024swebenchverified} as defined by \citet{zan2025multiswebenchmultilingualbenchmarkissue}, which comprises 45 tasks that required at least one hour to solve. Agents are given the issue text created by real Pull Requests and Issues from 12 popular Python repositories. 

\textbf{EdgeBench-Lite}: We randomly sample a subset of 10 from 51 public tasks from EdgeBench ~\citep{zhu2026edgebenchunveilingscalinglaws}, including nine optimization problems and one interactive game. Agents can interact with the task environment and receive feedback with a submission. The tasks are designed to be iteratively optimized with feedback.

\textbf{SWE-Marathon}: We keep the 15 CPU-only out of 20 tasks from SWE-Marathon-v1.1\citep{desai2026swemarathonagentsautonomouslycomplete}, which are multi-hour project-scale SWE tasks that challenge frontier coding agents.

Note that SBV-Hard and SWE-Marathon differ from EdgeBench-Lite in their evaluation design. SBV-Hard and SWE-Marathon evaluates task completion as a binary score, while EdgeBench-Lite is designed as an iteratively optimizable benchmark, where agents may submit many times within the time window to hill-climb on the continuous judge score. 

\subsection{Experimental arms}

To best isolate the memory effect, we design our own harness, which provides a minimal set of tools (\texttt{bash}, \texttt{read\_file}, \texttt{write\_file}, and \texttt{finish}), threshold-triggered compaction, and memory instructions (see Appendix~\ref{app: memory-instruction}). The harness also enforces turn, token, and time budgets; caps tool-output length; and handles infrastructure hiccups (e.g., API timeouts and environment-setup retries). Compaction is triggered solely by the harness, once the context reaches 75\% of the window; at that point a summariser model (identical to the solver model) produces a summary that replaces the prior context. Our simple harness does not limit the model's capability, as the results are comparable to models paired with their native harnesses.

\begin{itemize}[nosep, leftmargin=1em]

    \item \textbf{Control}: Each task starts with a fresh session and is solved independently by the model solver. 
    \item \textbf{ICL (in-context learning)}: This arm carries the conversation history forward so the agent can learn from previous tasks directly in context, with compaction when needed and no external memory store provided. 
    \item \textbf{File store}: Each task gets executed in fresh new sessions, but agent-written memory notes (in markdown files) get carried over between sessions. The agent \emph{decides} when and what to write, read, and update, using the same bash and file tools it uses for the task. The memory behaviors are largely \emph{model-driven}, with provided memory instructions. Note that here memory notes can be overwritten.
    \item \textbf{Mem0}~\citep{chhikara2025mem0}: This is a \emph{harness-driven} memory system. After each session, a lightweight LLM (GPT-6-Luna in our experiments) reads conversations and extracts facts into a persistent memory store, then the harness retrieves relevant memory notes (top-10 relevant) and injects them into subsequent task prompts. Mem0 uses an add-only (append-only) extraction and storage pipeline, so an old memory note can never be over-written.
\end{itemize}

In the cross-task setting, tasks are presented in a fixed order as a single long sequence, with experience carried forward through either an external memory store or in-context experience transfer. The cross-attempt setting follows the same experience-transfer protocol but additionally provides verifier feedback, allowing agents to retry a task after a failed attempt, up to a maximum of $N$ attempts per task. We use the following models in our experiments, covering both frontier open-weight and proprietary models: DeepSeek-V4.1-Flash-1017 (\cite{deepseekai2026deepseekv41flashpushinglimitskv}, high reasoning effort), Qwen3.8-27B (\cite{qwen38_27b}, medium reasoning effort), Nemotron-3.5-Super-VL (\cite{nvidia2026nemotron35superlightning}, default reasoning effort), Anthropic models and OpenAI models, including Haiku-5.5~\citep{anthropic2026haiku55}, Sonnet-5.5~\citep{anthropic2026sonnet55}, Opus-5.5~\citep{anthropic2026opus55}, 6-Luna~\citep{openai2026luna}, 6.1-Sol~\citep{openai2026sol61} and 6-Astra~\citep{openai2026astra}, all with default adaptive thinking with medium reasoning efforts.

\section{Results}

\definecolor{taskgreen}{HTML}{6AA624}
\definecolor{attemptblue}{HTML}{2F6FDB}
\definecolor{taskbg}{HTML}{F3F7EC}
\definecolor{attemptbg}{HTML}{EEF3FC}

\renewcommand{\arraystretch}{1.35}
\newcolumntype{L}[1]{>{\raggedright\arraybackslash}p{#1}}

\begin{table}[h]
\caption{Overview of our findings on \bench{}.}
\centering
\small
\begin{tabularx}{\textwidth}{*{4}{>{\raggedright\arraybackslash}X}}
\toprule
\multicolumn{2}{@{}l}{\cellcolor{taskbg}\textcolor{taskgreen}{\rule{3pt}{1.1ex}}\ \textbf{Cross-task}}
& \multicolumn{2}{l@{}}{\cellcolor{attemptbg}\textcolor{attemptblue}{\rule{3pt}{1.1ex}}\ \textbf{Cross-attempt}} \\
\multicolumn{2}{@{}l}{\cellcolor{taskbg}{\footnotesize\textit{DABStep $\cdot$ PolicyDesk $\cdot$ APIArch}}}
& \multicolumn{2}{l@{}}{\cellcolor{attemptbg}{\footnotesize\textit{SBV-Hard $\cdot$ EdgeBench-Lite $\cdot$ SWE-Marathon}}} \\
\midrule
\textbf{Memory enables token efficiency, but not consistent success}\par\smallskip
{\footnotesize Section~\ref{finding1} (Figure~\ref{fig:pareto-front-plot-cross-task}, Table~\ref{tab:cross-task-combined}})
&
\textbf{Memory re-use without re-checking on scope and validity}\par\smallskip
{\footnotesize Section~\ref{finding2} (Figure~\ref{fig:case-study-EU-refund-task-sonnet-5.5})}
&
\textbf{Retaining experience $\neq$ Better Re-attempts}\par\smallskip
{\footnotesize Section~\ref{finding3} (Figure~\ref{fig:sbv-hard}, Figure~\ref{fig:swe-marathon-reattempting})}
&
\textbf{Feedback detail and frequency matter}\par\smallskip
{\footnotesize Section~\ref{finding4} (Figure~\ref{fig:swe-marathon-reattempting}, Figure~\ref{fig:edgebench-reward-vs-num-attempts})} \\
\bottomrule
\end{tabularx}

\end{table}


\subsection{Cross-task transfer}

\begin{figure}[t!]
    \centering
    \includegraphics[width=\linewidth]{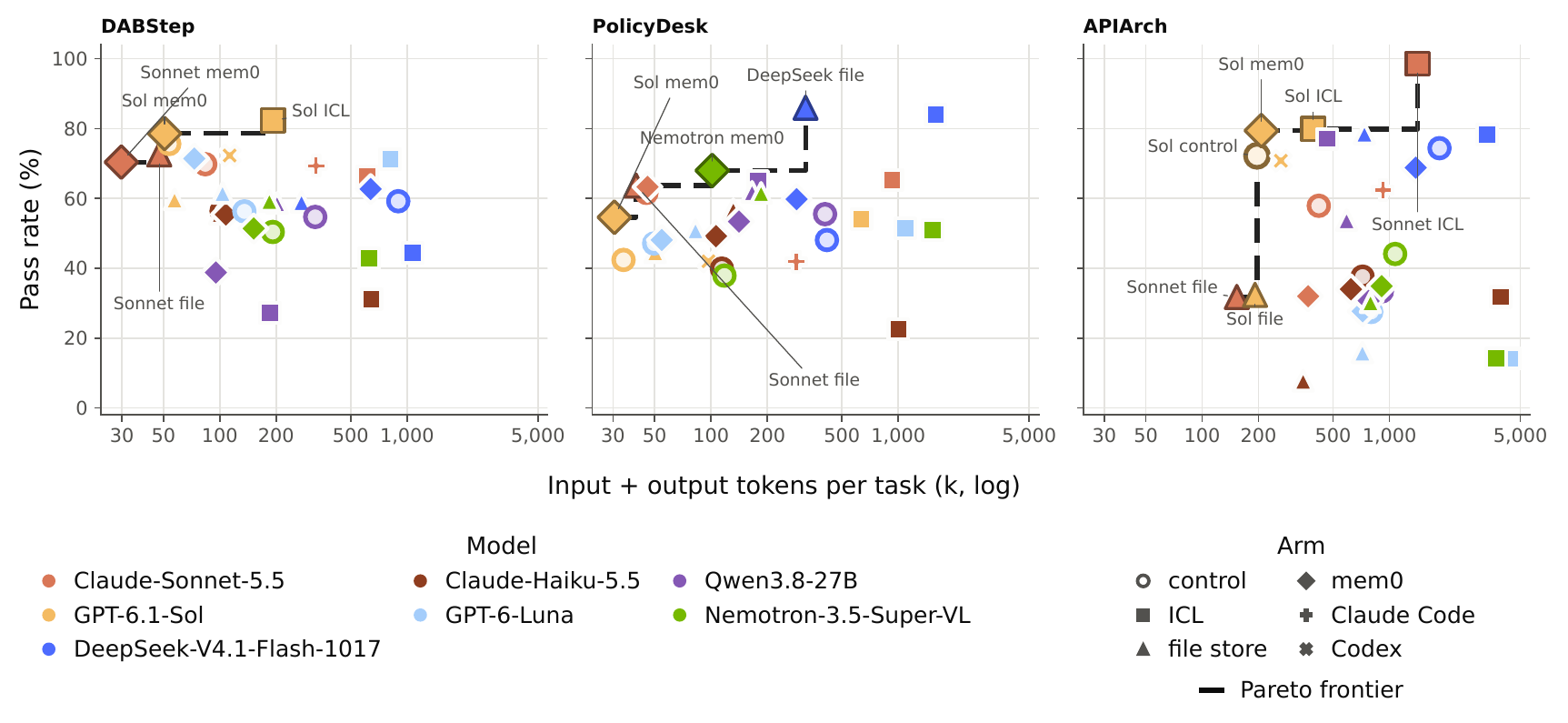}
    \caption{Average task pass rates (averaged over 3 seeds) versus token consumption pareto plot. The standard deviation of each model $\times$ arm pair is available in Table~\ref{tab:cross-task-combined}. For Mem0, the token usage by the memory extractor LLM is not counted.}
    \label{fig:pareto-front-plot-cross-task}
\end{figure}

\begin{figure}[t]
    \centering
    \includegraphics[width=\linewidth]{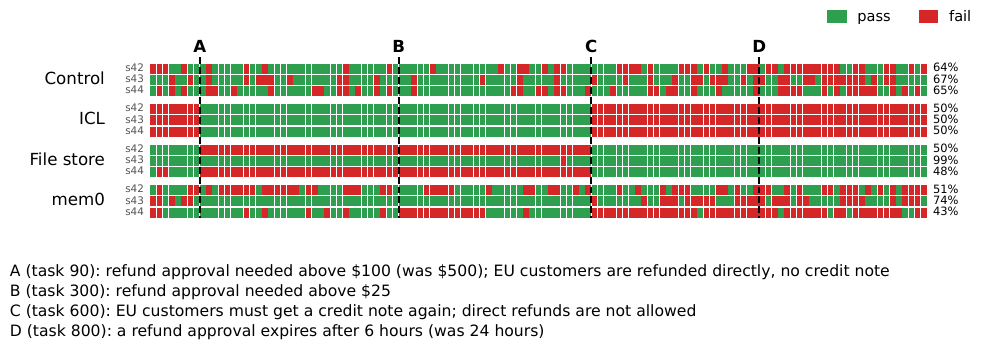}
    \caption{Seed variance across all EU refund tasks within PolicyDesk, with refund policy changes marked in the timeline: before A and after C, direct refund is impossible, and only credit note is allowed, while direct refund is allowed between A and C. Mem0 stores observations instead of rules, so each seed re-decides the same questions on every task; thus the seed variance is the spread of those repeated judgment calls. ICL insisted the direct refund rule across the 3 seeds, ignoring the API warning message.  File store seed 43 happens to write a general procedure into its memory -- "ALWAYS try refund first for EU; fall back to credit note only if it raises", which is consistently retrieved and applied, while seed 42 and 44 over-trust their \textbf{stale memory notes} before A saying that the refund always fails for EU.}
    \label{fig:case-study-EU-refund-task-sonnet-5.5}
\end{figure}

\subsubsection{Memory reduces exploration without consistently improving success}
\label{finding1}


We report the overall results from cross-task runs in Table~\ref{tab:cross-task-combined}. While the control arm always has low variance between seeds, all the rest arms have witnessed large variances in some of the runs, suggesting that memory is unreliable in the cross task setting. We additionally plot out task pass rates against token usage in  Figure~\ref{fig:pareto-front-plot-cross-task}: memory arms do not always outperform memory-free control arms. 
By reusing stored knowledge of the environment and execution procedures, agents can avoid rediscovering information on each task. However, these efficiency gains do not consistently translate into higher success rates: agents also reuse incorrect rules, outdated procedures, and task-specific conclusions. Memory can as well make an agent more efficient at following an unsuccessful approach. This finding and the associated caution echo those of \citet{zhang2026usefulmemoriesfaultycontinuously}.

\definecolor{better}{HTML}{D5EDD5}
\renewcommand{\arraystretch}{.95}
\begin{table*}[t]
\centering
\caption{Cross-task benchmark results: mean (sample standard deviation) across completed seeds. Token cells report input / output tokens, in thousands per recorded task. Shaded cells are better than the control arm of the same model (higher pass rate; token cells shaded when neither input nor output tokens exceed control and at least one is lower). Detailed per-benchmark statistics can be seen in Tables~\ref{tab:dabstep},~\ref{tab:policydesk-v5},~\ref{tab:apiarch-v3}.}
\label{tab:cross-task-combined}
\resizebox{\textwidth}{!}{%
\begin{tabular}{llrrrrrr}
\toprule
 & & \multicolumn{2}{c}{\textbf{DABStep}}
   & \multicolumn{2}{c}{\textbf{PolicyDesk}}
   & \multicolumn{2}{c}{\textbf{APIArch}} \\
\cmidrule(lr){3-4}\cmidrule(lr){5-6}\cmidrule(lr){7-8}
Model & Arm
 & Pass (\%) $\uparrow$ & Tokens: in / out $\downarrow$
 & Pass (\%) $\uparrow$ & Tokens: in / out $\downarrow$
 & Pass (\%) $\uparrow$ & Tokens: in / out $\downarrow$ \\
\midrule
\multirow{5}{*}{Claude-Sonnet-5.5} & control & 69.8 (1.0) & 79.8 (2.4) / 3.8 (0.1) & 61.6 (0.9) & 43.0 (0.3) / 2.2 (0.0) & 57.9 (2.4) & 408.3 (3.0) / 11.1 (0.2) \\
 & ICL & 66.3 (3.0) & 608.9 (47.7) / 1.2 (0.1) & \cellcolor{better}65.3 (24.1) & 926.3 (127.9) / 1.2 (0.1) & \cellcolor{better}98.6 (0.1) & 1,412.1 (69.9) / 2.8 (0.3) \\
 & file store & \cellcolor{better}72.6 (17.2) & \cellcolor{better}46.2 (7.3) / 1.3 (0.4) & \cellcolor{better}63.7 (23.2) & \cellcolor{better}38.7 (0.5) / 1.1 (0.0) & 31.8 (39.8) & \cellcolor{better}149.8 (26.7) / 3.3 (0.3) \\
 & mem0 & \cellcolor{better}70.4 (6.4) & \cellcolor{better}28.2 (5.9) / 1.6 (0.3) & \cellcolor{better}63.3 (14.8) & 43.9 (3.8) / 1.9 (0.1) & 32.0 (25.0) & \cellcolor{better}358.9 (16.8) / 8.6 (0.9) \\
 & Claude Code & 69.4 (0.6) & 322.9 (6.4) / 4.0 (0.1) & 41.9 (1.1) & 283.0 (2.6) / 2.3 (0.0) & \cellcolor{better}62.4 (1.7) & 909.5 (5.8) / 12.7 (0.3) \\
\midrule
\multirow{5}{*}{GPT-6.1-Sol} & control & 75.6 (0.7) & 52.7 (0.4) / 1.0 (0.0) & 42.4 (0.2) & 32.5 (1.2) / 1.6 (0.0) & 72.2 (1.1) & 193.2 (2.2) / 3.0 (0.0) \\
 & ICL & \cellcolor{better}82.3 (0.6) & 191.9 (1.5) / 0.5 (0.0) & \cellcolor{better}54.1 (0.5) & 633.9 (9.1) / 0.7 (0.0) & \cellcolor{better}79.9 (0.5) & 390.2 (17.3) / 2.0 (0.1) \\
 & file store & 59.7 (26.9) & 56.4 (5.1) / 0.9 (0.2) & \cellcolor{better}44.6 (0.6) & 48.9 (3.7) / 1.4 (0.1) & 32.4 (41.0) & 188.0 (23.5) / 3.5 (0.1) \\
 & mem0 & \cellcolor{better}78.6 (5.8) & \cellcolor{better}49.7 (4.5) / 1.0 (0.1) & \cellcolor{better}54.6 (2.4) & \cellcolor{better}29.3 (1.2) / 1.2 (0.1) & \cellcolor{better}79.4 (4.3) & 203.9 (2.7) / 3.1 (0.1) \\
 & Codex & 72.3 (0.7) & 111.7 (2.2) / 1.2 (0.0) & 42.0 (0.9) & 95.4 (1.9) / 1.5 (0.0) & 70.8 (0.4) & 259.1 (1.4) / 3.9 (0.1) \\
\midrule
\multirow{4}{*}{DeepSeek-V4.1-Flash} & control & 59.2 (0.5) & 845.1 (5.9) / 52.0 (0.8) & 48.1 (2.1) & 377.2 (1.7) / 38.7 (0.4) & 74.4 (1.4) & 1,757.6 (10.7) / 91.6 (2.1) \\
 & ICL & 44.4 (9.9) & 1,071.7 (211.0) / 1.4 (0.3) & \cellcolor{better}84.1 (19.1) & 1,580.4 (293.6) / 2.5 (0.2) & \cellcolor{better}78.3 (0.8) & 3,308.1 (1,359.5) / 6.3 (1.9) \\
 & file store & 59.0 (26.8) & \cellcolor{better}262.7 (27.3) / 10.3 (4.0) & \cellcolor{better}86.0 (6.6) & \cellcolor{better}312.3 (83.0) / 7.5 (1.9) & \cellcolor{better}78.6 (0.6) & \cellcolor{better}721.9 (99.1) / 12.6 (2.3) \\
 & mem0 & \cellcolor{better}62.7 (0.6) & \cellcolor{better}600.0 (202.4) / 38.8 (12.6) & \cellcolor{better}59.8 (2.3) & \cellcolor{better}265.8 (21.2) / 20.6 (2.6) & 68.8 (4.1) & \cellcolor{better}1,322.1 (93.9) / 58.0 (6.5) \\
\midrule
\multirow{5}{*}{Claude-Haiku-5.5} & control & 56.4 (1.4) & 97.5 (1.5) / 4.7 (0.1) & 39.9 (0.7) & 109.3 (1.8) / 5.0 (0.0) & 37.6 (2.4) & 690.6 (5.4) / 27.8 (0.3) \\
 & ICL & 31.2 (4.4) & 644.3 (58.3) / 0.5 (0.1) & 22.5 (2.7) & 1,000.6 (43.2) / 1.4 (0.0) & 31.8 (27.5) & 3,924.6 (490.0) / 5.7 (0.9) \\
 & file store & 55.6 (4.5) & \cellcolor{better}97.5 (1.8) / 2.4 (0.1) & \cellcolor{better}56.9 (33.3) & 128.2 (16.4) / 3.3 (0.1) & 7.8 (1.4) & \cellcolor{better}338.8 (70.4) / 7.3 (1.3) \\
 & mem0 & 55.4 (2.1) & 102.9 (4.3) / 4.8 (0.2) & \cellcolor{better}49.2 (4.8) & \cellcolor{better}101.9 (10.5) / 4.4 (0.4) & 34.0 (0.4) & \cellcolor{better}599.9 (39.4) / 22.6 (1.2) \\
\midrule
\multirow{5}{*}{GPT-6-Luna} & control & 56.3 (1.2) & 129.9 (6.3) / 5.3 (0.2) & 47.1 (0.4) & 45.4 (1.1) / 4.3 (0.1) & 27.5 (1.6) & 779.1 (10.7) / 19.6 (0.9) \\
 & ICL & \cellcolor{better}71.3 (7.1) & 813.5 (180.0) / 0.7 (0.2) & \cellcolor{better}51.4 (0.8) & 1,088.5 (156.5) / 1.1 (0.1) & 14.1 (7.3) & 4,382.6 (1,283.0) / 2.3 (0.7) \\
 & file store & \cellcolor{better}61.6 (15.0) & \cellcolor{better}100.2 (8.6) / 3.2 (0.4) & \cellcolor{better}50.9 (6.3) & 78.1 (18.3) / 4.5 (0.5) & 15.9 (0.5) & \cellcolor{better}699.1 (69.5) / 17.7 (1.8) \\
 & mem0 & \cellcolor{better}71.4 (9.2) & \cellcolor{better}70.7 (5.5) / 2.4 (0.4) & \cellcolor{better}48.1 (1.3) & 50.7 (5.1) / 3.9 (0.5) & \cellcolor{better}27.7 (6.4) & \cellcolor{better}704.2 (35.9) / 15.0 (0.6) \\
\midrule
\multirow{4}{*}{Qwen3.8-27B} & control & 54.7 (0.8) & 300.4 (74.3) / 22.8 (4.0) & 55.5 (0.2) & 391.0 (20.4) / 15.4 (1.4) & 33.4 (2.0) & 876.1 (20.4) / 34.1 (3.1) \\
 & ICL & 27.2 (4.0) & \cellcolor{better}183.3 (9.9) / 2.1 (0.8) & \cellcolor{better}65.0 (21.1) & \cellcolor{better}176.5 (17.9) / 1.8 (0.3) & \cellcolor{better}77.1 (1.1) & \cellcolor{better}459.2 (50.3) / 3.7 (0.4) \\
 & file store & \cellcolor{better}58.7 (18.5) & \cellcolor{better}193.8 (19.9) / 8.4 (0.9) & \cellcolor{better}61.9 (26.2) & \cellcolor{better}161.1 (6.3) / 4.5 (0.9) & \cellcolor{better}53.8 (5.8) & \cellcolor{better}578.3 (60.7) / 12.1 (1.0) \\
 & mem0 & 38.8 (16.4) & \cellcolor{better}88.1 (37.3) / 7.2 (3.2) & 53.4 (2.1) & \cellcolor{better}134.7 (43.9) / 6.4 (1.4) & 30.7 (7.4) & \cellcolor{better}745.1 (10.7) / 29.6 (1.7) \\
\midrule
\multirow{4}{*}{Nemotron-3.5-Super-VL} & control & 50.4 (4.5) & 178.8 (34.0) / 12.9 (1.8) & 37.9 (2.1) & 106.3 (8.0) / 11.7 (0.2) & 44.1 (2.3) & 1,023.4 (33.1) / 48.9 (0.8) \\
 & ICL & 42.8 (12.1) & 624.4 (96.5) / 1.1 (0.0) & \cellcolor{better}50.9 (2.7) & 1,527.3 (139.1) / 2.7 (0.1) & 14.3 (1.0) & 3,696.5 (1,195.5) / 9.5 (1.0) \\
 & file & \cellcolor{better}59.3 (2.0) & \cellcolor{better}172.4 (5.4) / 11.6 (0.4) & \cellcolor{better}61.6 (7.7) & 175.1 (9.8) / 10.0 (0.5) & 30.3 (3.7) & \cellcolor{better}760.5 (73.5) / 30.9 (0.8) \\
 & mem0 & \cellcolor{better}51.4 (5.5) & 138.2 (23.6) / 13.4 (1.6) & \cellcolor{better}68.0 (5.7) & \cellcolor{better}92.4 (8.3) / 9.1 (0.6) & 34.9 (8.7) & \cellcolor{better}866.4 (44.6) / 42.2 (4.2) \\
\bottomrule
\end{tabular}%
}
\end{table*}




\textbf{Model-driven memory writes are inconsistent.} In the file store arm, memory writes and reads are model-driven. We observe two forms of inconsistency in memory writes: First, writes vary across seeds. In the case study in Figure~\ref{fig:case-study-EU-refund-task-sonnet-5.5}, only one of the three Sonnet-5.5 $\times$ File store seeds records a general procedure in response to the same event. Second, writes can conflict within a single run as memory evolves. For example, in DABStep, the task manual states that ``If a field is set to null it means that it applies to all possible values of that field.'' Yet the agent repeatedly stores conflicting interpretations of empty-array selectors in persistent memory, leading to task failures. Across successive memory rewrites by GPT-6-Luna, the recorded interpretation follows this pattern: \emph{null = unrestricted matching (\yes) → rule overwritten → null = zero matching introduced and reinforced (\no) → rule overwritten → null = unrestricted matching reintroduced (\yes).}

\begin{figure}[h!]
    \centering
    \includegraphics[width=\linewidth]{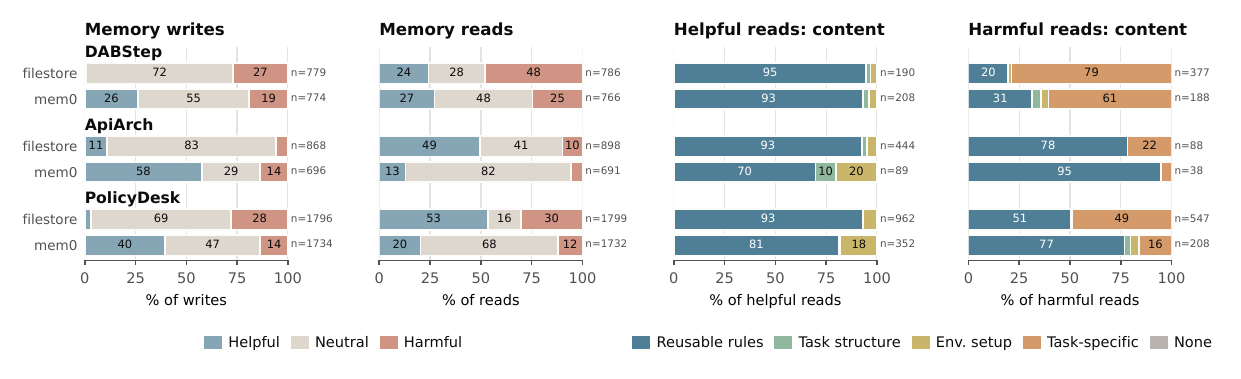}
    \caption{Memory audits from cross-task benchmark runs (pooled from DeepSeek-V4.1-Flash, GPT-6.1-Sol and Sonnet-5.5 results). The judge model is Opus-5.5. Most harmful memory reads are task-specific observations or wrongly-deduced reusable rules.}
    \label{fig:mem-reads-writes-auditing-cross-task-setting}
\end{figure}

\textbf{Many memory notes are too task-specific.}
We conducted a thorough audit of memory read/write events on 3 models' logs from running the 3 cross-task benchmarks in Figure~\ref{fig:mem-reads-writes-auditing-cross-task-setting}, which shows that a major source of harmful reads is task-specific notes. Models not only write task-specific notes, but also fail to distinguish them from generalizable ones at read time. We inspect three GPT-6-Luna $\times$ Mem0 seeds, which differ widely in pass rate on total-fee calculation tasks. In seed 42, no facts about rule selection is retrieved among the top10 notes, even though relevant facts exist in the memory database. The agent therefore solves the task as in the control arm and answers correctly. In seed 44, by contrast, the agent retrieves a previously stored answer from a task-specific note and reuses the pre-calculated value directly, which leads to failure. We ablated on the usage of a more powerful extractor model, and the impact is limited (Appendix~\ref{app: mem0-extractor-ablation}).

\subsubsection{Agents reuse conclusions without reliably checking their scope or validity}
\label{finding2}

\textbf{Memory tolerates noise but can retain stale information.} Our case studies reveal a distinction between robustness to irrelevant information and the ability to keep memory current. As illustrated in Figure~\ref{fig:case-study-EU-refund-task-sonnet-5.5}, two file store runs retain stale memory notes between A and C, causing task failures. By contrast, agents appear robust to the noise tasks introduced into PolicyDesk and APIArch. Each stream contains 100 such tasks: PolicyDesk interruptions explicitly leave company policy unchanged and prohibit operational writes, while APIArch tasks involve routine renaming, input corrections, and entitlement overrides valid for a single run only. Noise-related content frequently reaches subsequent core tasks. Nevertheless, we observe no core-task failure attributable to this content. These findings suggest that agents can tolerate irrelevant or explicitly temporary information, while keeping previously relevant memory up to date remains a challenge.

\textbf{Reuse of unvalidated experience can propagate early errors.} Several configurations with external memory or carried context exhibit substantially greater variation across seeds than the memory-free control. Our case studies suggest one explanation: agents retain early conclusions—including incorrect or overly specific interpretations—and repeatedly reuse them without verification (Appendix~\ref{app: case-study-on-seed-variance}). Although task solving is inherently stochastic, this variability largely averages out across tasks in the memory-free arm. With memory, early errors can instead influence many subsequent decisions, amplifying differences across seeds. This pattern occurs with both external memory and ICL. Reassessing prior conclusions or validating them against the task environment before reuse may help mitigate this error propagation.

\subsection{Cross-attempt transfer}

In the cross-attempt setting, we allow up to 10 attempts per run, stopping once task success is recorded, and use Best-of-10 as the baseline. Verifier feedback is required to determine whether another attempt is needed. We therefore also examine how the frequency and level of detail of this feedback affect performance. The full verifier feedback is referred to as \emph{oracle feedback}, as opposed to \emph{binary feedback}, which only denotes task's pass/fail state. EdgeBench does not provide a binary success criterion; for this benchmark, the condition labeled binary feedback instead always tells the model that its previous attempt failed and instructs it to continue solving the task. Throughout this section, we use model-driven file store memory to illustrate the effects of memory.

\subsubsection{Retaining experience does not consistently outperform independent retries}
\label{finding3}

\newcommand{\tokpair}[2]{%
  {\footnotesize\color{gray} #1\,/\,#2}%
}

\begin{figure}[h!]
    \centering
    \includegraphics[width=\linewidth]{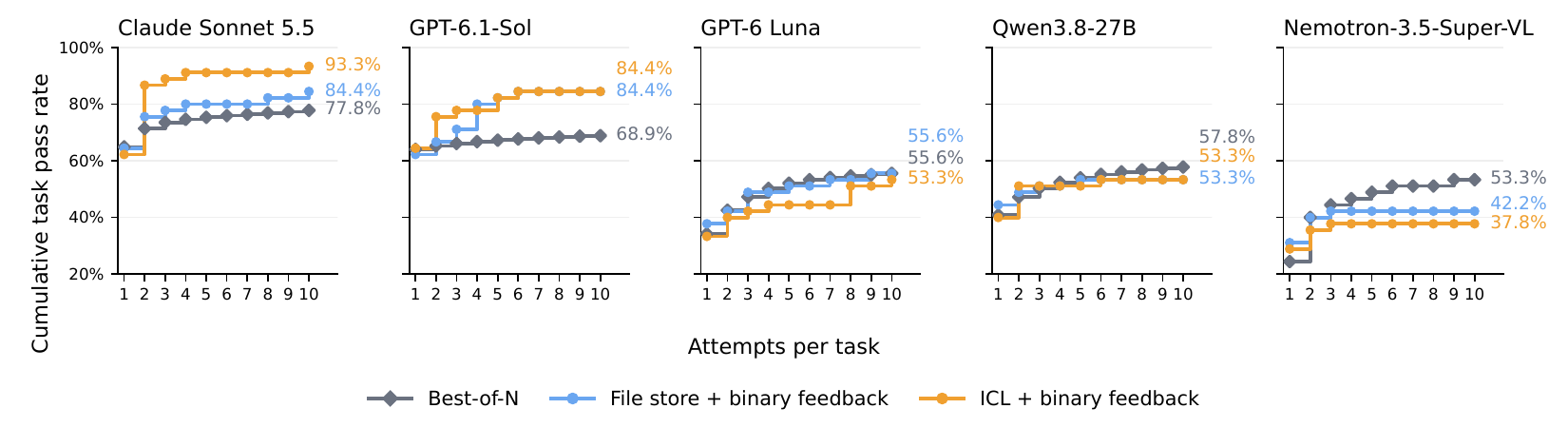}
    \caption{SWE-Bench-Verified-Hard: Scaling behavior of Best-of-$N$ sampling versus $N$-fold reattempts with different forms of memory. Agents receive only binary feedback between attempts. Under binary feedback, retained experience improves final success for Sonnet-5.5 and GPT-6.1-Sol, provides no advantage for GPT-6-Luna and Qwen3.8-27B, and degrades performance for Nemotron-3.5-Super-VL.}
    \label{fig:sbv-hard}
\end{figure}

\textbf{Gains from memory depend on the model and task.} An effective memory system should help agents learn from failed attempts and progressively narrow the search space. While repeated sampling may eventually discover a successful solution by chance, memory can make this search more efficient by guiding subsequent attempts away from unproductive approaches. This benefit, however, depends on the model’s ability to diagnose failures and translate past experience into actionable improvements. When solving SBV-hard (Figure~\ref{fig:sbv-hard}), memory arms of smaller models such as GPT-6-Luna, Qwen3.8-27B and Nemotron-3.5-Super-VL fail to outperform Best-of-N baseline, while this is unlocked for the more capable Claude-Sonnet-5.5 and GPT-6.1-Sol.

\begin{figure}[h!]
    \centering
    \includegraphics[width=
    \linewidth]{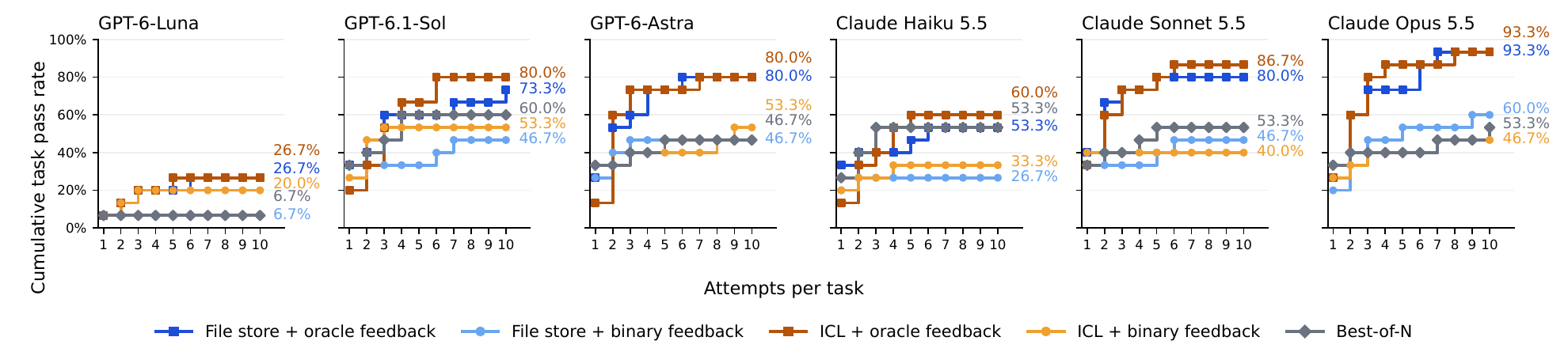}
    \caption{SWE-Marathon: Pass rates versus number of attempts for a subset of 15 CPU tasks. The model solvers are named above each figure. Each attempt starts with a fresh session and a reset workspace; only agent-written memory notes/in-context history persist. We compare binary outcome feedback against detailed verifier feedback, allowing up to 10 attempts per task and stopping upon success. Token usage per setting is shown in Figure~\ref{fig:swe-marathon-token-usage-and-pass-rates} and Table~\ref{tab:swe-marathon-tokens}. More capable models use file store memory more effectively and more efficiently.}
    \label{fig:swe-marathon-reattempting}
\end{figure}

On SWE-Marathon, we compare Anthropic and OpenAI models under different feedback levels and experience-transfer mechanisms. As shown in Figure~\ref{fig:swe-marathon-reattempting}, retaining experience does not consistently yield gains over independent sampling even for the most powerful models: with binary feedback, file store matches Best-of-10 for GPT-6-Astra and solves only one additional task for Claude-Opus-5.5. This indicates that memory alone does not guarantee self-improvement.

\subsubsection{Feedback detail and frequency shape the benefits of memory} 
\label{finding4}
\textbf{Detailed verifier feedback strengthens memory-based self-improvement.} On SWE-Marathon (Figure~\ref{fig:swe-marathon-reattempting}), detailed verifier feedback yields substantially higher performance than binary feedback across all evaluated models, whether experience is retained in context or through an external file store memory. Stronger models benefit more: with file store, GPT-6-Astra and Opus-5.5 achieve pass rates of 80.0\% and 93.3\% under detailed feedback, compared with 46.7\% and 60.0\% under binary feedback. These results suggest that model capability and retained experience alone are insufficient for reliable self-improvement: \emph{diagnostic feedback helps agents turn prior failures into actionable revisions}. We additionally observe that more capable models use external file store memory combined with oracle feedback more effectively and efficiently (Appendix~\ref{app: x-attempt-token-usage}).

\begin{figure}[h!]
    \centering
    \includegraphics[width=\linewidth]{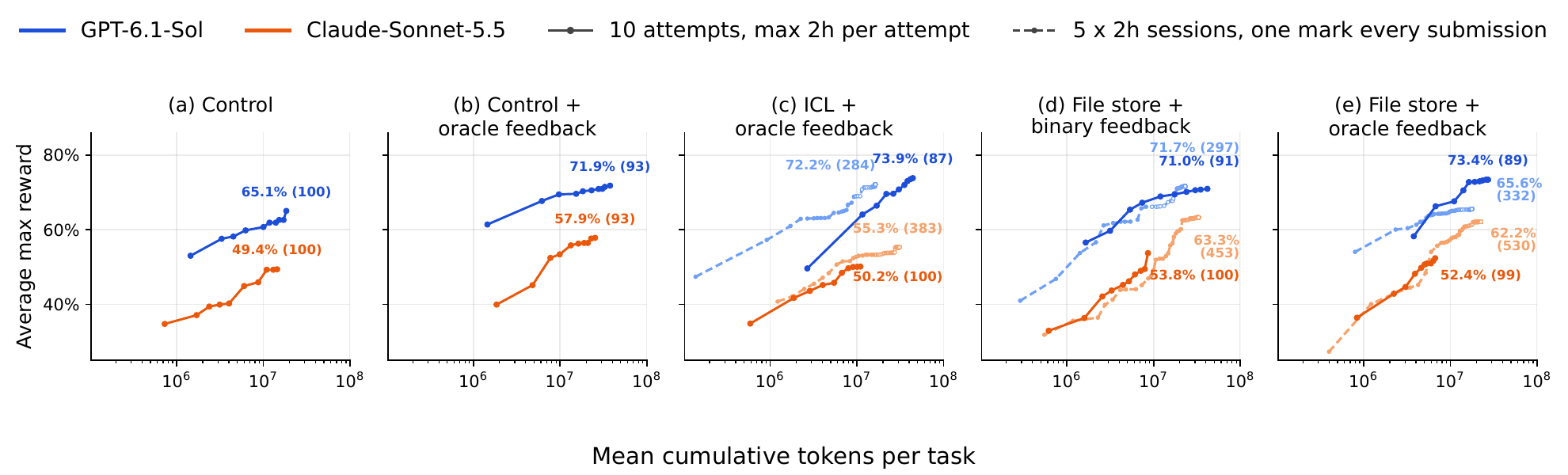}
    \caption{EdgeBench: Total token usage versus average max reward. Agents are evaluated under two protocols. (1) Single submission: up to 10 attempts, each attempt ends when the agent calls \texttt{finish} or hits the 2-hour limit; (2) Unlimited submission: 5 sessions of up to 2 hours each, during which the agent may submit to the verifier as often as it likes. Numbers in parentheses give total submissions per setting, i.e. how much verifier feedback each arm received. The two models respond differently: GPT-6.1-Sol runs long attempts and hurts from frequent attempting and shorter attempts, whereas Sonnet-5.5 runs short attempts and improves when it can submit frequently.}
    \label{fig:edgebench-reward-vs-num-attempts}
\end{figure}

\textbf{The apparent benefit of memory changes with the interaction protocol.} EdgeBench allows agents to improve through repeated verifier submissions, so gains attributed to memory may also depend on access to feedback. We compare two protocols in Figure~\ref{fig:edgebench-reward-vs-num-attempts}: ten attempts, each starting in a fresh session with a single verifier submission; and five two-hour sessions, each allowing unlimited verifier submissions. Under the ten-attempt protocol, carrying verifier feedback across attempts (panel b) and using an external memory store (panel d) yield comparable gains over the Best-of-10 independent-sampling baseline (panel a). Combining oracle feedback with either in-context experience transfer (panel c) or external memory (panel e) yields further gains for GPT-6.1-Sol, but no clear additional gains for Claude-Sonnet-5.5. Inspecting the trajectories, we find that Sonnet-5.5 ends its attempts substantially earlier than GPT-6.1-Sol and benefits more from additional attempts with verifier feedback. These results highlight the need to account for attempt duration and feedback frequency when evaluating the benefits of memory.

\begin{figure}
    \centering
\includegraphics[width=\linewidth]{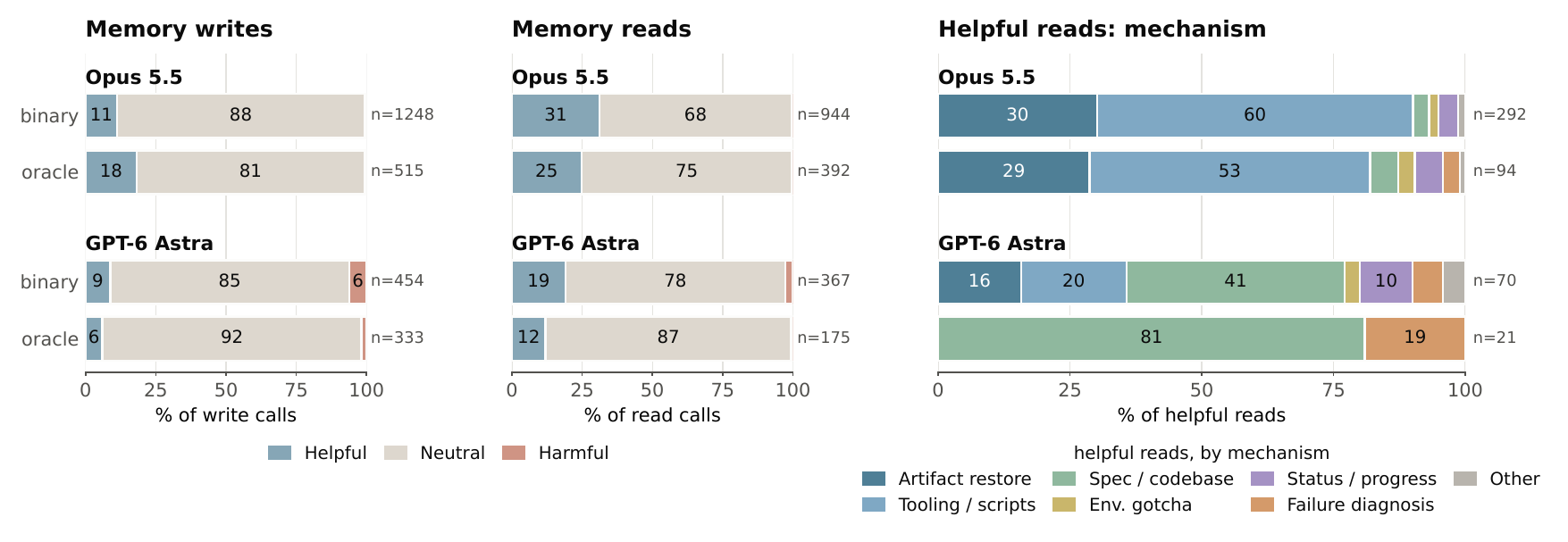}
    \caption{Memory behaviors auditing for SWE-Marathon runs. Artifact restore means a saved work product (tarball, source mirror, snapshot) that can be unpacked or copied back into the workspace, which saves rebuilding from scratch; Tooling/scripts mean a reusable program kept in \texttt{/memory}  that the agent runs or rewrites, of which the value is in the logic. Spec/codebase means prose or notes about the task spec or codebase: requirements, API details, structure, which the agent reads and then writes code itself. A full analysis across all 6 models is available at Figure~\ref{fig:memory-audit-SWE-Marathon-full}.}
    \label{fig:memory-audit-swe-marathon}
\end{figure}

\textbf{Memory often preserves progress rather than diagnoses failure.} We did an audit on all the memory events for the SWE-Marathon runs, as presented in Figure~\ref{fig:memory-audit-swe-marathon}. More than 80\% helpful memory reads are concentrated around restoring work progress between the attempts, reducing exploration costs. Opus-5.5 does it in a more explicit way, by saving artifacts that can be directly copied over for later attempts, while GPT-6-Astra notes down instructions, from which agents can easily reconstruct the previous task states. Moreover, we observe a small portion of memory reads in failure analysis, which are lessons agents summarized from earlier attempts, and deadends to avoid.

\section{Discussions and conclusions}

\textbf{Does compaction degrade performance?} Many of our ICL runs trigger $>15$ compactions, yet we observe no corresponding decline in task pass rates (see Appendix~\ref{app: compaction} for a detailed analysis). By contrast, compaction-related degradation was the most frequently reported failure mode in our user survey (Figure~\ref{fig:survey-res}). This discrepancy suggests that current benchmarks may not adequately capture the complexity and variability of real-world workflows, or that users misattribute task degradation to multiple compactions.

\textbf{Do agents learn from experience?} Yes, but experience reuse through memory is currently unreliable. Across our benchmark, external memory can reduce repeated exploration without consistently improving task success. Agents retain incorrect conclusions, overgeneralize task-specific observations, and reuse outdated procedures, allowing early errors to influence subsequent tasks. Similar failures occur with in-context experience transfer, suggesting that reliable reuse requires more than a particular storage backend.

Memory also supports progress across attempts, but preserving work does not necessarily imply learning from failure. Gains over independent sampling depend on model capability and the feedback protocol. Evaluating memory-based self-improvement therefore requires separating the benefits of retained experience from those of additional verifier feedback and computation.

Our findings motivate memory systems that better distinguish reusable knowledge from individual observations, validate recalled lessons, and revise superseded rules. They also motivate evaluating token efficiency, task success, and variation across runs together. While our controlled environments cannot capture the full complexity of practical deployments, \bench{} provides a testbed for studying when accumulated experience enables dependable improvement.

\newpage
\paragraph{Acknowledgement.} We thank Jeremy Jordan, Tara Safavi, Alessio Devoto, Yu-Hsuan Tseng, Peter Belcak, Meriem Boubdir, Alice Gatti and Martina Gonzalez Vilas for their feedback and discussions throughout the project. We also thank all NVIDIAns who filled out the survey, which serves as the foundation of this project.

\bibliography{bib}

@misc{egg2025dabstepdataagentbenchmark,
      title={DABstep: Data Agent Benchmark for Multi-step Reasoning}, 
      author={Alex Egg and Martin Iglesias Goyanes and Friso Kingma and Andreu Mora and Leandro von Werra and Thomas Wolf},
      year={2025},
      eprint={2506.23719},
      archivePrefix={arXiv},
      primaryClass={cs.LG},
      url={https://arxiv.org/abs/2506.23719}, 
}

@article{xu2026mem,
  title={A-mem: Agentic memory for llm agents},
  author={Xu, Wujiang and Liang, Zujie and Mei, Kai and Gao, Hang and Tan, Juntao and Zhang, Yongfeng},
  journal={Advances in Neural Information Processing Systems},
  volume={38},
  pages={17577--17604},
  year={2026}
}

@misc{hu2026continuallearningmovesmemory,
      title={When Continual Learning Moves to Memory: A Study of Experience Reuse in LLM Agents}, 
      author={Qisheng Hu and Quanyu Long and Wenya Wang},
      year={2026},
      eprint={2604.27003},
      archivePrefix={arXiv},
      primaryClass={cs.LG},
      url={https://arxiv.org/abs/2604.27003}, 
}

@inproceedings{maharana2024evaluating,
  title={Evaluating very long-term conversational memory of llm agents},
  author={Maharana, Adyasha and Lee, Dong-Ho and Tulyakov, Sergey and Bansal, Mohit and Barbieri, Francesco and Fang, Yuwei},
  booktitle={Proceedings of the 62nd Annual Meeting of the Association for Computational Linguistics (Volume 1: Long Papers)},
  pages={13851--13870},
  year={2024}
}

@article{wu2024longmemeval,
  title={Longmemeval: Benchmarking chat assistants on long-term interactive memory},
  author={Wu, Di and Wang, Hongwei and Yu, Wenhao and Zhang, Yuwei and Chang, Kai-Wei and Yu, Dong},
  journal={arXiv preprint arXiv:2410.10813},
  year={2024}
}

@article{he2026memoryarena,
  title={MemoryArena: Benchmarking Agent Memory in Interdependent Multi-Session Agentic Tasks},
  author={He, Zexue and Wang, Yu and Zhi, Churan and Hu, Yuanzhe and Chen, Tzu-Ping and Yin, Lang and Chen, Ze and Wu, Tong Arthur and Ouyang, Siru and Wang, Zihan and others},
  journal={arXiv preprint arXiv:2602.16313},
  year={2026}
}

@article{asawa2026continual,
  title={Continual learning bench: Evaluating frontier AI systems in real-world stateful environments},
  author={Asawa, Parth and Glaze, Christopher M and Orlanski, Gabriel and Ramakrishnan, Ramya and Xu, Benji and Biswal, Asim and Chen, Vincent Sunn and Sala, Frederic and Zaharia, Matei and Gonzalez, Joseph E},
  journal={arXiv preprint arXiv:2606.05661},
  year={2026}
}

@misc{rathi2026dolphinbenchmappingparetofrontier,
      title={DolphinBench: Mapping the Pareto Frontier of Agent Memory}, 
      author={Soumil Rathi and Deshraj Yadav and Taranjeet Singh},
      year={2026},
      eprint={2609.24971},
      archivePrefix={arXiv},
      primaryClass={cs.CL},
      url={https://arxiv.org/abs/2609.24971}, 
}

@misc{fan2026vibemembenchevaluatingmemorysystems,
      title={VibeMemBench: Evaluating Memory Systems for Coding Agents on Real Repository Coding Tasks}, 
      author={Liyang Fan and Yingcheng Shi and Yongbin Li and Chenghao Sun and Xin Chen and Xander Xu and Hu Wei and Shiwen Ni and Min Yang and Jieping Ye},
      year={2026},
      eprint={2609.23570},
      archivePrefix={arXiv},
      primaryClass={cs.SE},
      url={https://arxiv.org/abs/2609.23570}, 
}

@misc{wang2026evomembenchbenchmarkingagentmemory,
      title={EvoMemBench: Benchmarking Agent Memory from a Self-Evolving Perspective}, 
      author={Yuyao Wang and Zhongjian Zhang and Mo Chi and Kaichi Yu and Yuhan Li and Miao Peng and Bing Tong and Chen Zhang and Yan Zhou and Jia Li},
      year={2026},
      eprint={2605.18421},
      archivePrefix={arXiv},
      primaryClass={cs.CL},
      url={https://arxiv.org/abs/2605.18421}, 
}

@misc{liu2026statebench,
  author       = {Liu, Lewis and Yadav, Nishant},
  title        = {Introducing {STATE-Bench}: A benchmark for {AI} agent memory},
  howpublished = {Microsoft Open Source Blog},
  year         = {2026},
  month        = may,
  day          = {19},
  url          = {https://opensource.microsoft.com/blog/2026/05/19/introducing-state-bench-a-benchmark-for-ai-agent-memory/},
  note         = {Accessed: 2026-10-06}
}

@inproceedings{
hu2026evaluating,
title={Evaluating Memory in {LLM} Agents via Incremental Multi-Turn Interactions},
author={Yuanzhe Hu and Yu Wang and Julian McAuley},
booktitle={The Fourteenth International Conference on Learning Representations},
year={2026},
url={https://openreview.net/forum?id=DT7JyQC3MR}
}

@misc{zhu2026swecontextbenchbenchmark,
      title={SWE Context Bench: A Benchmark for Context Learning in Coding}, 
      author={Jiayuan Zhu and Junde Wu and Minhao Hu and Shengda Zhu and Jiazhen Pan and Weixiang Shen and Yijun Yang and Fenglin Liu and Jianye Hao and Yueming Jin and Qirong Ho and Min Xu},
      year={2026},
      eprint={2602.08316},
      archivePrefix={arXiv},
      primaryClass={cs.SE},
      url={https://arxiv.org/abs/2602.08316}, 
}

@inproceedings{
tavakoli2026beyond,
title={Beyond a Million Tokens: Benchmarking and Enhancing Long-Term Memory in {LLM}s},
author={Mohammad Tavakoli and Alireza Salemi and Carrie Ye and Mohamed Abdalla and Hamed Zamani and J Ross Mitchell},
booktitle={The Fourteenth International Conference on Learning Representations},
year={2026},
url={https://openreview.net/forum?id=y59hf5lrMn}
}

@misc{zhou2025mementofinetuningllmagents,
      title={Memento: Fine-tuning LLM Agents without Fine-tuning LLMs}, 
      author={Huichi Zhou and Yihang Chen and Siyuan Guo and Xue Yan and Kin Hei Lee and Zihan Wang and Ka Yiu Lee and Guchun Zhang and Kun Shao and Linyi Yang and Jun Wang},
      year={2025},
      eprint={2508.16153},
      archivePrefix={arXiv},
      primaryClass={cs.LG},
      url={https://arxiv.org/abs/2508.16153}, 
}

@misc{zhu2026rsiagentautonomousexplorationrecursive,
      title={RSIAgent: Autonomous Exploration for Recursive Self-improvement in New Environments},
      author={Sibo Zhu and Shicheng Fan and Xinyue Wang and Wenyi Wu and Kun Zhou and Biwei Huang},
      year={2026},
      eprint={2609.15364},
      archivePrefix={arXiv},
      primaryClass={cs.AI},
      url={https://arxiv.org/abs/2609.15364},
}

@article{yu2026recuris,
  title   = {Recursive Experiential--Working Memory Evolution for Long-Horizon Agent Harnesses},
  author  = {Yu, Zhaochen and Wu, Yingcheng and Yin, Zhenfei and Chen, Kaiyuan and Zhao, Zhe and Wang, Mengdi and Yan, Shuicheng and Yang, Ling},
  journal = {arXiv preprint arXiv:2608.24876},
  year    = {2026}
}

@article{wu2026automem,
  title={AutoMem: Automated Learning of Memory as a Cognitive Skill},
  author={Wu, Shengguang and Zhu, Hao and Zhang, Yuhui and Wang, Xiaohan and Yeung-Levy, Serena},
  journal={arXiv preprint arXiv:2607.01224},
  year= {2026}
}

@misc{wang2023voyageropenendedembodiedagent,
      title={Voyager: An Open-Ended Embodied Agent with Large Language Models}, 
      author={Guanzhi Wang and Yuqi Xie and Yunfan Jiang and Ajay Mandlekar and Chaowei Xiao and Yuke Zhu and Linxi Fan and Anima Anandkumar},
      year={2023},
      eprint={2305.16291},
      archivePrefix={arXiv},
      primaryClass={cs.AI},
      url={https://arxiv.org/abs/2305.16291}, 
}

@inproceedings{zhao2024expel,
  title={Expel: Llm agents are experiential learners},
  author={Zhao, Andrew and Huang, Daniel and Xu, Quentin and Lin, Matthieu and Liu, Yong-Jin and Huang, Gao},
  booktitle={Proceedings of the AAAI Conference on Artificial Intelligence},
  volume={38},
  number={17},
  pages={19632--19642},
  year={2024}
}

@inproceedings{
wang2025agent,
title={Agent Workflow Memory},
author={Zora Zhiruo Wang and Jiayuan Mao and Daniel Fried and Graham Neubig},
booktitle={Forty-second International Conference on Machine Learning},
year={2025},
url={https://openreview.net/forum?id=NTAhi2JEEE}
}

@misc{zan2025multiswebenchmultilingualbenchmarkissue,
      title={Multi-SWE-bench: A Multilingual Benchmark for Issue Resolving}, 
      author={Daoguang Zan and Zhirong Huang and Wei Liu and Hanwu Chen and Linhao Zhang and Shulin Xin and Lu Chen and Qi Liu and Xiaojian Zhong and Aoyan Li and Siyao Liu and Yongsheng Xiao and Liangqiang Chen and Yuyu Zhang and Jing Su and Tianyu Liu and Rui Long and Kai Shen and Liang Xiang},
      year={2025},
      eprint={2504.02605},
      archivePrefix={arXiv},
      primaryClass={cs.SE},
      url={https://arxiv.org/abs/2504.02605}, 
}

@misc{wu2026longmemevalv2evaluatinglongtermagent,
      title={LongMemEval-V2: Evaluating Long-Term Agent Memory Toward Experienced Colleagues}, 
      author={Di Wu and Zixiang Ji and Asmi Kawatkar and Bryan Kwan and Jia-Chen Gu and Nanyun Peng and Kai-Wei Chang},
      year={2026},
      eprint={2605.12493},
      archivePrefix={arXiv},
      primaryClass={cs.CL},
      url={https://arxiv.org/abs/2605.12493}, 
}

@inproceedings{suzgun2026dynamic,
  title={Dynamic cheatsheet: Test-time learning with adaptive memory},
  author={Suzgun, Mirac and Yuksekgonul, Mert and Bianchi, Federico and Jurafsky, Dan and Zou, James},
  booktitle={Proceedings of the 19th Conference of the European Chapter of the Association for Computational Linguistics (Volume 1: Long Papers)},
  pages={7080--7106},
  year={2026}
}

@inproceedings{ouyang2026reasoningbank,
  title={Reasoningbank: Scaling agent self-evolving with reasoning memory},
  author={Ouyang, Siru and Yan, Jun and Hsu, I and Chen, Yanfei and Jiang, Ke and Wang, Zifeng and Han, Rujun and Le, Long and Daruki, Samira and Tang, Xiangru and others},
  booktitle={International Conference on Learning Representations},
  volume={2026},
  pages={94327--94354},
  year={2026}
}

@article{shu2026agentcl,
  title={AgentCL: Toward Rigorous Evaluation of Continual Learning in Language Agents},
  author={Shu, Yiheng and Guti{\'e}rrez, Bernal Jim{\'e}nez and Jonnalagedda, Saisri Padmaja and Yao, Yuguang and Sun, Huan and Su, Yu},
  journal={arXiv preprint arXiv:2606.02461},
  year={2026}
}

@inproceedings{zhang2026agentic,
  title={Agentic context engineering: Evolving contexts for self-improving language models},
  author={Zhang, Qizheng and Hu, Changran and Upasani, Shubhangi and Ma, Boyuan and Hong, Fenglu and Kamanuru, Vamsidhar and Rainton, Jay and Wu, Chen and Ji, Mengmeng and Li, Hanchen and others},
  booktitle={International Conference on Learning Representations},
  volume={2026},
  pages={86069--86100},
  year={2026}
}

@misc{zhu2026edgebenchunveilingscalinglaws,
      title={EdgeBench: Unveiling Scaling Laws of Learning from Real-World Environments}, 
      author={Deyao Zhu and Xin Zhou and Shengling Qin and Xuekai Zhu and Hangliang Ding and Shu Zhong and Zixin Wen and Zhonglin Xie and Chenhui Gou and Linxuan Ren and Yueyang Wang and Junfeng Zhong and Rui Liu and Tian Gao and Yangguang Lin and Jingyuan Zhang and Maojia Song and Xuan Qi and Jinhong Wu and Chenyang Zhang and Yinzhu Piao and Ziru Niu and Hongbin Lin and Lingxiang Meng and Peng Tang and Chengyao Tang and Shanyu Wu and Huanyu Zheng and Yu Liu and Liya Zhu and He Wang and Ming Ding and Ziyu Wan and Hao Liu and Sibo Wang and Haotian Zhu and Xintian Zhang and Nan Chai and Yipeng Liu and Panhao Lai and Sihang Yuan and Zixin Su and Ge Zhang and Wangchunshu Zhou and Yantao Du and Wenhao Huang and Guang Shi},
      year={2026},
      eprint={2607.05155},
      archivePrefix={arXiv},
      primaryClass={cs.CL},
      url={https://arxiv.org/abs/2607.05155}, 
}

@misc{desai2026swemarathonagentsautonomouslycomplete,
      title={SWE-Marathon: Can Agents Autonomously Complete Ultra-Long-Horizon Software Work?}, 
      author={Rishi Desai and Jesse Hu and Joan Cabezas and Neel Harsola and Pratyush Shukla and Roey Ben Chaim and Adnan El Assadi and Omkaar Mukund Kamath and Fenil Faldu and Prannay Hebbar and Jiankai Sun and Yiyuan Li and Pramod Srinivasan and Ishan Gupta and Christopher Settles and Daniel Wang and Derek Chen and Pranav Raja and Albert Liu and Marek Šuppa and Nevasini Sasikumar and Luyang Kong and Erik Quintanilla and Xiangyi Li and Ivan Bercovich and Steven Dillmann},
      year={2026},
      eprint={2606.07682},
      archivePrefix={arXiv},
      primaryClass={cs.SE},
      url={https://arxiv.org/abs/2606.07682}, 
}

@inproceedings{
jimenez2024swebench,
title={{SWE}-bench: Can Language Models Resolve Real-world Github Issues?},
author={Carlos E Jimenez and John Yang and Alexander Wettig and Shunyu Yao and Kexin Pei and Ofir Press and Karthik R Narasimhan},
booktitle={The Twelfth International Conference on Learning Representations},
year={2024},
url={https://openreview.net/forum?id=VTF8yNQM66}
}

@misc{openai2024swebenchverified,
  title        = {Introducing {SWE}-bench Verified},
  author       = {Neil Chowdhury and James Aung and Chan Jun Shern and Oliver Jaffe and Dane Sherburn and Giulio Starace and Evan Mays and Rachel Dias and Marwan Aljubeh and Mia Glaese and Carlos E. Jimenez and John Yang and Kevin Liu and Aleksander Madry},
  year         = {2024},
  howpublished = {OpenAI Blog},
  url          = {https://openai.com/index/introducing-swe-bench-verified/}
}

@article{
jia2025the,
title={The {AI} Hippocampus: How Far are We From Human Memory?},
author={Zixia Jia and Jiaqi Li and Yipeng Kang and Yuxuan Wang and Tong Wu and Quansen Wang and Xiaobo Wang and Shuyi Zhang and Junzhe Shen and Qing Li and Siyuan Qi and Yitao Liang and Di He and Zilong Zheng and Song-Chun Zhu},
journal={Transactions on Machine Learning Research},
issn={2835-8856},
year={2025},
url={https://openreview.net/forum?id=Sk7pwmLuAY},
note={}
}

@article{letta2026frontiermemoryv1,
  author = {{Letta Research}},
  title = {FrontierMemory 1.0: Benchmarking continual learning through memory.},
  journal = {FrontierMemory Blog},
  year = {2026},
  month = {October},
  url = {https://frontiermemory.com/blog/v1/},
}

@misc{salle2026benchmarkssurprisinglycompactionfriendly,
      title={Benchmarks Are Surprisingly Compaction-Friendly}, 
      author={Jeanne Salle and Hardik Bhatnagar and Matthias Bethge and Sahar Abdelnabi and Maksym Andriushchenko},
      year={2026},
      eprint={2610.31778},
      archivePrefix={arXiv},
      primaryClass={cs.LG},
      url={https://arxiv.org/abs/2610.31778}, 
}

@article{chhikara2025mem0,
  title={Mem0: Building production-ready ai agents with scalable long-term memory},
  author={Chhikara, Prateek and Khant, Dev and Aryan, Saket and Singh, Taranjeet and Yadav, Deshraj},
  journal={arXiv preprint arXiv:2504.19413},
  year={2025}
}

@misc{deepseekai2026deepseekv41flashpushinglimitskv,
      title={DeepSeek-V4.1-Flash: Pushing the Limits of KV Cache Compression}, 
      author={DeepSeek-AI and Anyi Xu and B. Li and Bangcai Lin and Bing Xue and BingCheng Xian and Bingzheng Xu and Bochao Wu and Bowei Zhang and Boyi Deng and C. C. Yu and Chao Jin and Chaofan Lin and Chen Dong and Chenbing Wang and Chenfan Feng and Chengda Lu and Chenggang Zhao and Chengqi Deng and Chengyuan Zhang and Chenhao Xu and Chenqi Zhao and Chenze Shao and Chuhao Wang and Chuqi Zhang and Damai Dai and Dejian Yang and Deli Chen and Di Huang and Di Wu and Donghao Li and Erhang Li and Eric Fu and F. Zhou and Fangwei Zhou and Fangyun Lin and Fangzhou Yuan and Feiyu Xia and Fucong Dai and Guangbo Hao and Guanglin Li and Guanting Chen and Guoai Cao and Guofan Fan and Guolai Meng and Guowei Li and Haichuan Zhang and Haiyang Ma and Haiyang Shen and Han Li and Han Yu and Han Zhang and Hangyuan Deng and Hanwei Xu and Hanxiang Xu and Hanxun Zhong and Hao Guo and Hao Jiang and Hao Li and Hao Qin and Haodong Wen and Haofen Liang and Haofeng Huang and Haohua Liu and Haoling Zhang and Haoming Luo and Haoran Yang and Haotian Xu and Haotian Yuan and Haoting Huang and Haowen Luo and Haoyang Cai and Haoyu Chen and Haozhe Ji and Hengran Zhang and Hengrui Wang and Hengxu Wu and Honghui Ding and Hongxuan Tang and Huadong Wang and Huanqi Cao and Huazuo Gao and Hui Qu and Hui Zeng and J. Yang and J. H. Jin and J. H. Zhang and J. X. Zou and Jia Yu and Jiahui Zhou and Jiajun Chen and Jialiang Huang and Jialin Zhao and Jiamin Tang and Jian Zhou and Jianan Tong and Jianwen Li and Jiaqi Zhu and Jiarui Wang and Jiasheng Ye and Jiashi Li and Jiaxin Xu and Jiaying Ding and Jibai Lu and Jiewen Hu and Jin Yan and Jincheng Zhai and Jingchang Chen and Jingcheng Hu and Jingli Zhou and Jingsheng Xu and Jingting Xiang and Jingyan Yun and Jingyang Yuan and Jingyuan Cheng and Jinhua Zhu and Jinpeng Wang and Jinyi Chen and Jinyi Hu and Jiping Yu and Jueliang Guo and Junbo Pei and Junbo Sun and Junguang Jiang and Junjie Qiu and Junkang Zhou and Junqi Liu and Junren Li and Junxian Li and Junxiao Song and Junyi Guo and Kai Dong and Kaifeng Chen and Kaige Gao and Kang Guan and Kangdong Yuan and Ke Hong and Ke Xu and Kefan Zhao and Kexin Ji and Kexin Zhang and Kexing Zhou and Kuai Yu and Lan Zhang and Lean Wang and Lecong Zhang and Lei Wang and Letian Gao and Liang Zhao and Liansheng Xu and Lihua Guo and Lingxiao Luo and Lingyue Fu and Litao Deng and Litong Wang and Liyue Zhang and Longhao Chen and Lu Chen and Luotian Huang and Luyao Ma and Luyao Wang and M. S. Di and Max Mei and Menghao Ye and Miao Cui and Mingchuan Zhang and Minghua Zhang and Minghui Tang and Mingjing Zhang and Mingqi Wei and Mingshu Chen and Mingxing Liu and Mingxu Zhou and Mingyu Xu and Mingyu Yang and Mingze Wang and Muyang Chen and Ni Shentu and Ning Wang and Niufang Ning and Panpan Huang and Peixin Cong and Peiyi Wang and Peiyuan Xin and Pengfei Ren and Pengfei Yan and Pengle Zhang and Qi Kang and Qi Tang and Qiancheng Wang and Qiang Li and Qihao Zhu and Qingyang Li and Qinyu Chen and Qiushi Du and Qizhou Guo and Rongxian Xu and Rui Ding and Rui Hu and Rui Tian and Rui Yu and Ruidong Zhu and Ruifan Xu and Ruihan Yang and Ruihang Xia and Ruijie Lu and Ruilin Geng and Ruipeng Hong and Ruiqi Ge and Ruisong Zhang and Ruize Sun and Ruizhe Pan and Runji Wang and Runqian Chen and Runxin Xu and Ruohong Tian and Ruomeng Shen and Ruoyu Zhang and Ryan X. and S. H. Liu and Shanghao Lu and Shangyan Zhou and Shanhuang Chen and Shaofei Cai and Shaoheng Nie and Shaoyuan Chen and Shengding Hu and Shengkai Lin and Shengwen Ran and Shengyu Liu and Shengyuan Jia and Shi Bai and Shi Feng and Shicheng Xu and Shichun Liu and Shiqiang Hu and Shirong Ma and Shiyu Wang and Shiyuan Feng and Shufan Gong and Shuhan Lin and Shuiping Yu and Shunfeng Zhou and Shuo Yang and Shuomeng Wang and Shuting Guo and Shuting Pan and Shuying Yu and Sinuo Cao and Siyi Lin and Sizhe Chen and Songyang Chen and Songyang Zhou and Tao Ni and Tao Yun and Tian Jin and Tian Pei and Tian Ye and Tianle Lin and Tianran Ji and Tianyi Cui and Tianyuan Yue and Tingting Yu and Tongrui Xiong and Wangding Zeng and Wei Liu and Wei Zhang and Weibin Xu and Weihao Zeng and Weilin Zhao and Wen Liu and Wenfeng Liang and Wenjie Pang and Wenjing Luo and Wenjing Yao and Wenjun Gao and Wenkai Shao and Wenkai Yang and Wenli Zhang and Wenlu Wang and Wenlve Huang and Wenqian Yan and Wentao Zhang and Xi Gao and Xiang He and Xiang Li and Xiangli Li and Xiangwen Wang and Xiangying Zhang and Xiankui Wei and Xiao Bi and Xiaodong Liu and Xiaohan Wang and Xiaojian Qu and Xiaokang Chen and Xiaokang Zhang and Xiaotao Nie and Xiaoyao Zou and Xiaoyuan Li and Xicheng Guo and Xieting Chu and Xin Cheng and Xin Liu and Xin Xie and Xinbo Xu and Xingchao Liu and Xingchen Liu and Xingkai Yu and Xingyou Li and Xintong Yao and Xinyang Chen and Xinyong Jiang and Xinyu Yang and Xinyu Yang and Xu Chen and Xuanyu Wang and Xubei Zhong and Xuecheng Su and Xuejie Liu and Xuheng Lin and Xujie Fan and Xuncheng Zhao and Xuwei Fu and Y. C. Yan and Y. H. Jiang and Y. T. Wu and Y. W. M. and Y. Z. Wang and Yafei Gao and Yang Yang and Yang Zhang and Yanru Ma and Yanwen Huang and Yao Li and Yao Li and Yao Meng and Yao Zhao and Yaofeng Sun and Yaohui Wang and Yaoyang Ye and Yehang Yin and Yexinrui Wu and Yi Qian and Yi Tao and Yi Yu and Yichao Zhang and Yichen Jiang and Yicheng Wang and Yifan Ding and Yifan Shi and Yifeng Peng and Yifeng Zhai and Yijia Wu and Yiliang Xiong and Yilun Wang and Ying He and Ying Zhou and Yingjia Luo and Yinmin Zhong and Yiping Wang and Yisong Wang and Yixiang Zhang and Yixiao Chen and Yixuan Tan and Yixuan Wei and Yiyang Ma and Yiyao Yang and Yiyuan Liu and Yizai Cai and Yizhen Wei and Yizhi Wang and Yonglun Yang and Yongqi Zhuo and Yongqiang Guo and Yongtong Wu and Yu Wu and Yu Zhang and Yuan Bian and Yuan Cheng and Yuan Ou and Yuan Sun and Yuanfan Xu and Yuanhang Sun and Yuanhao Li and Yuchen Liu and Yuchen Yao and Yudong Han and Yuduan Wang and Yuhan Wu and Yuhao Meng and Yuheng Zou and YuKun Li and Yunchuan Wang and Yunfan Xiao and Yunfan Xiong and Yupeng Chen and Yuqian Cao and Yuqian Wang and Yuqing Chen and Yushun Zhang and Yutong Lin and Yuwei Xiao and Yuxian Gu and Yuxiang Chen and Yuxiang Huang and Yuxiang Luo and Yuxiang You and Yuxin Chen and Yuxin Xiang and Yuxuan Liu and Yuxuan Zhou and Yuyang Zhou and Yuzhe Guo and Yuzhen Huang and Yuzhuo Bai and Z. Y. Z. and Zanlin Ni and Zehao Wang and Zehua Zhao and Zehui Ren and Zejun Zhao and Zhangli Sha and Zhanying Wang and Zhaochen Zhang and Zhaoshuai Du and Zhe Fu and Zhean Xu and Zhenda Xie and Zheng Liu and Zhengyan Zhang and Zhenhua Dong and Zhewen Hao and Zhibang Wang and Zhibin Gou and Zhicheng Ma and Zhihao Li and Zhihong Shao and Zhihuan Huang and Zhijie Li and Zhirui Lu and Zhixian Huang and Zhixuan Chen and Zhixuan Chen and Zhixuan Pan and Zhiyu Wu and Zhizhou Ren and Zhu He and Zhuoshu Li and Zhuping Zhang and Zian Xu and Zihao Wang and Zihui Gu and Zijia Zhu and Zili Zhang and Zilin Li and Zilong Hou and Zilong Lyu and Ziqiao Wang and Ziwei Xie and Ziya Zhang and Ziyi Gao and Zizheng Pan and Zonglin Li and Zongqing Yao and Zui Chen and Zuofan Wu and Chenchen Ling and Chengyu Hou and Chong Chen and D. Li and Di Qi and Dongjie Ji and Fang Wei and Fanyi Xia and Fei Xie and Feiyi Tan and Hailong Guo and Haiyan Zhai and Hui Zhou and Huihui Tan and Huijie Li and Jia Luo and Jia Song and Jialu Cai and Jian Liang and Jiangting Zhou and Jiaqi Gao and Jiayi Shao and Jie Chen and Jieyu Yang and Jin Chen and Jingde Zhang and Jingzi Zhou and Jinqian Wang and Jinyang Liu and JinZhao Sun and Junhua Ling and Junmin Zheng and Kaicheng Yang and Ke Xu and Le Su and Leyi Xia and Liangfeng Ding and Lin Zhuo and Linwang Ma and Linyan Zhu and Liyu Cai and Luqi Yao and M. K. Zhang and Meng Li and Miao Lin and Miaojun Wang and Min Zhang and Mingming Li and Mingming Wang and Mingze Yin and Minmin Han and Nan Cao and Ning Wang and Ningxin Ma and Panpan Wang and Peihan Lin and Peng Sun and Peng Zhang and Qian Ying and Qiang Xiang and Qiao Wang and Qingmiao Mao and Qiwei Jiang and Rongli Jin and Ruyi Chen and Sha Tao and Shangmian Sun and Shaoqing Wu and Shichao Zou and Si Lei and Tianyang Zhang and Tianyu Sun and Tingting Yin and W. L. Xiao and Wei An and Wei Li and Wei Wang and Weiwei Lin and Wenqing Hou and X. Lin and Xiangfei Meng and Xianzhu Huang and Xiao Peng and Xiaoqian Li and Xiaoting Zhang and Xiaowen Sun and Xiaoxiang Wang and Xiaoyu Ye and Xinrou Zhang and Xinyu Zhang and Xue Cao and Xueyin Chen and Yanan Zhou and Yanhong Xu and Yao Xia and Yao Xu and Yi Shao and Yihong Zhang and Yiling Ma and Ying Tang and Yining Lou and Yiru Chen and Yishi Piao and Yixuan Chen and Yong Xiong and Yuchen Xuan and Yuehan Yang and Yuer Xu and Yukun Zha and Yunxian Ma and Yuping Lin and Yuting Yan and Yutong Xie and Yuwen Sheng and Yuxuan Zhu and Zekai Zhang and Zhe Ju and Zhenzhen Lin and Zheren Gao and Zheyang Sun and Zhigang Yan and Zhongyu Wu and Zi Wang and Zihua Qu and Ziling Yan and Ziyi Wan},
      year={2026},
      eprint={2609.19969},
      archivePrefix={arXiv},
      primaryClass={cs.CL},
      url={https://arxiv.org/abs/2609.19969}, 
}

@misc{qwen38_27b,
    title        = {{Qwen3.8-27B}},
    author       = {{Qwen Team}},
    year         = {2026},
    month        = {August},
    howpublished = {Hugging Face model card},
    url          = {https://huggingface.co/Qwen/Qwen3.8-27B},
    note         = {Accessed 2026-11-18}
}

@misc{anthropic2026opus55,
  author       = {{Anthropic}},
  title        = {Introducing {Claude Opus 5.5}},
  year         = {2026},
  month        = sep,
  day          = {22},
  howpublished = {\url{https://www.anthropic.com/claude-opus-5-5}},
  note         = {Model ID: claude-opus-5-5. System card: \url{https://www.anthropic.com/claude-opus-5-5-system-card}. Accessed 2026-11-05}
}

@misc{anthropic2026sonnet55,
  author       = {{Anthropic}},
  title        = {Introducing {Claude Sonnet 5.5}},
  year         = {2026},
  month        = sep,
  day          = {28},
  howpublished = {\url{https://www.anthropic.com/claude-sonnet-5-5}},
  note         = {Model ID: claude-sonnet-5-5. System card: \url{https://www.anthropic.com/claude-sonnet-5-5-system-card}. Accessed 2026-11-05}
}

@misc{anthropic2026haiku55,
  author       = {{Anthropic}},
  title        = {Introducing {Claude Haiku 5.5}},
  year         = {2026},
  month        = oct,
  day          = {7},
  howpublished = {\url{https://www.anthropic.com/claude-haiku-5-5}},
  note         = {Model ID: claude-haiku-5-5. System card: \url{https://www.anthropic.com/claude-haiku-5-5-system-card}. Accessed 2026-11-05}
}

@misc{openai2026astra,
  author       = {{OpenAI}},
  title        = {{GPT-6 Astra}: A New Generation of Intelligence},
  year         = {2026},
  month        = sep,
  day          = {3},
  howpublished = {\url{https://openai.com/index/gpt-6-astra/}},
  note         = {Model ID: gpt-6-astra. Accessed 2026-11-05}
}

@misc{openai2026luna,
  author       = {{OpenAI}},
  title        = {Introducing {GPT-6 Sol} and {Luna}},
  year         = {2026},
  month        = sep,
  day          = {22},
  howpublished = {\url{https://openai.com/index/introducing-gpt-6-sol-and-luna/}},
  note         = {Model ID for Luna: gpt-6-luna. Accessed 2026-11-05}
}

@misc{openai2026sol61,
  author       = {{OpenAI}},
  title        = {Introducing {GPT-6.1 Sol}},
  year         = {2026},
  month        = sep,
  day          = {29},
  howpublished = {\url{https://openai.com/index/introducing-gpt-6-1-sol/}},
  note         = {Model ID: gpt-6.1-sol. Accessed 2026-11-05}
}

@misc{belcak2026dontneedlongcontext,
      title={You don't need long context}, 
      author={Peter Belcak and Saurav Muralidharan and Jindong Jiang and Yonggan Fu and Wonmin Byeon and Hanrong Ye and Ryan Angilly and Ali Taghibakhshi and Shih-Yang Liu and Siru Ouyang and Greg Heinrich and Pavlo Molchanov},
      year={2026},
      eprint={2611.05306},
      archivePrefix={arXiv},
      primaryClass={cs.AI},
      url={https://arxiv.org/abs/2611.05306}, 
}

@misc{zhang2026usefulmemoriesfaultycontinuously,
      title={Useful Memories Become Faulty When Continuously Updated by LLMs}, 
      author={Dylan Zhang and Yanshan Lin and Zhengkun Wu and Yihang Sun and Bingxuan Li and Dianqi Li and Hao Peng},
      year={2026},
      eprint={2605.12978},
      archivePrefix={arXiv},
      primaryClass={cs.AI},
      url={https://arxiv.org/abs/2605.12978}, 
}

@misc{nvidia2026nemotron35superlightning,
      title={Nemotron 3.5 Super and Lightning: Open, Efficient Mixture-of-Experts Hybrid Mamba-Transformer Models for Agentic AI}, 
      author={NVIDIA and Aastha Jhunjhunwala and Aayushi Ashokkumar Srivastava and Abhibha Gupta and Abhinav Garg and Abhinav Khattar and Achsah Wildish and Adam Rajfer and Adi Renduchintala and Adil Asif and Adriana Flores Miranda and Aileen Zaman and Aishwarya Chhabra and Akanksha Shukla and Akhiad Bercovich and Alejandra Rico and Aleksa Gordic and Aleksander Ficek and Alex Gronskiy and Alex Steiner and Alexander Bukharin and Alexandre Milesi and Ali Roshan Ghias and Ali Shehper and Ali Taghibakhshi and Alice Gatti and Alisa Liu and Alok Kumar and Alok Tripathy and Amala Sanjay Deshmukh and Aman Miryala and Aman Shanbhag and Ameya Sunil Mahabaleshwarkar and Ameya Velingker and Amir Klein and Amir Samani and Amit Zuker and Amnon Geifman and Anahita Bhiwandiwalla and Ananth Subramaniam and Andre Manoel and Andrea Santilli and Andrew Tao and Andrii Skliar and Anil Thomas and Anish Mahishi and Anna Shors and Anna Warno and Anuj Doshi and Anusha Kamath and Anwith Kiran and Ao Tang and Arham Mehta and Arnab Dhara and Arnav Komaragiri and Arnav Kundu and Arti Jain and Arun Rao and Arun Venkatesan and Arushi Goel and Asha Anoosheh and Ashish Vaswani and Ashwath Aithal and Asif Ahamed and Asma Kuriparambil Thekkumpate and Aswin Visva and Atefeh Sohrabizadeh and Avinash Vem and Ayush Dattagupta and Benedikt Schifferer and Benjamin Chislett and Bernard Nguyen and Besmira Nushi and Bilal Kartal and Bita Darvish Rouhani and Bobby Chen and Boris Ginsburg and Boxin Wang and Brandon Norick and Branislav Kisacanin and Brendan Johnson and Brian Dang and Brian Yu and Bryan Catanzaro and Byung-Kwan Lee and Carlo del Mundo and Chankyu Lee and Chantal Hwang and Charles Wang and Charlie Truong and Chen Cui and Cheng Wang and Cheng-Ping Hsieh and Chenhan Yu and Chenjie Luo and Chintan Patel and Chris Alexiuk and Chris Johnson and Chris Wing and Christian Munley and Coco Li and Collin McCarthy and Cynthia Gao and Dan Su and Dan Zhao and Dane Corneil and Danial Mohseni Taheri and Daniel Afrimi and Daniel Fatade and Daniel Lo and Daniel Machlab and Daniel Serebrenik and Daniele Molinari and Daniil Sorokin and Daria Gitman and Daria Levy and David Mosallanezhad and David Yu and Deepak Narayanan and Dev Churiwala and Devin O'Kelly and Dhruv Nathawani and Di Allan Wu and Dima Rekesh and Dina Yared and Dipendra Misra and Divyanshu Kakwani and Dmitry Belenko and Dominic Manno and Dongyang Fan and Dor Tsur and Duncan Riach and Dustin VanStee and Dylan Lu and Edgar Minasyan and Ehsan Hosseini-Asl and Eileen Long and Elena Lantz and Ellie Evans and Elliott Ning and Elvis Chen and Emanuel Scoullos and Eric Chung and Eric Harper and Eric Pham-Hung and Eric Tramel and Eric Yang and Erik Arakelyan and Evelina Bakhturina and Ewa Dobrowolska and Fadi Saady and Farzan Memarian and Fay Wang and Fei Jia and Felipe Soares and Felipe Vieira Frujeri and Feng Chen and Fengguang Lin and Ferenc Galko and Frankie Siino and Frederic Lafrance and Fuxiao Liu and Gantavya Bhatt and Garvit Kulshreshtha and George Armstrong and Giulio Lovisotto and Gomathy Venkata Krishnan and Gosia Lazuka and Grace Lam and Greg Heinrich and Greg Pauloski and Grzegorz Chlebus and Guilin Liu and Guo Chen and Guoming Zhang and Guyue Huang and Haifeng Qian and Hanrong Ye and Hao Gao and Hao Zhang and Haoqin Tu and Haran Kumar Shiv Kumar and Haribhau Hud and Harris Nover and Harrison Saturley-Hall and Harshil Kotamreddy and Hemil Desai and Henry Estela and Hexin Wang and Himanshu Singh and Hui Wang and Hung-Yueh Chiang and Igor Gitman and Ilia Karmanov and Ilya Loshchilov and Ingo Guehring and Itay Neeman and Ivan Moshkov and Jacky Kwok and Jakub Slowikowski and James Shen and Jane Polak Scowcroft and Jared Casper and Jatin Mitra and Jeff Willette and Jenna Diamond and Jenny Chen and Jesse Oliver and Jessica Medina and Jiacheng Xu and Jialin Song and Jian Hu and Jian Tu and Jian Zhang and Jiantao Jiao and Jiaqi Zeng and Jie-Fang Zhang and Jimmy Zhang and Jin Xu and Jingyu Xin and Jinhang Choi and Joey Conway and Joey Guman and John Kamalu and John Liu and John Roberts and Johnny Greco and Jonah Alben and Jonas Yang and Jonathan Cohen and Jonathan Li and Jonathan Raiman and Joseph Jennings and Juhi Mittal and Julia Gusak and Julien Veron Vialard and June Yang and Junkeun Yi and Jupinder Parmar and Ka Shun Shum and Kaiwen Shi and Kajal Jain and Kanishk Singla and Karan Sapra and Kari Briski and Kateryna Chumachenko and Katherine Huang and Katie Lyons and Keith Wyss and Keshav Santhanam and Keval Morabia and Kevin Shih and Kezhi Kong and Khanh Nguyen and Khushi Bhardwaj and Kiran Praveen and Konstantinos Krommydas and Krishna Puvvada and Krzysztof Pawelec and Kushal Shah and Li Ding and Lily Lee and Linda Liu and Linglin Jing and Luis Vega and Maarten Van Segbroeck and Mahan Fathi and Mahdi Nazemi and Maka Dong and Makesh Narsimhan Sreedhar and Maor Ashkenazi and Marc Cuevas and Marcin Chochowski and Marco Pavone and Markus Kliegl and Marta Stepniewska-Dziubinska and Martina Gonzalez Vilas and Martyna Patelka and Matan Rusanovsky and Matthieu Le and Matty Machczynski and Matvei Novikov and Mauricio Ferrato and Meenakshi Sharma and Mehrzad Samadi and Melissa Corpuz and Melissa Saelzer and Meng Xin and Mengru Wang and Mengxi Wu and Meriem Boubdir and Michael Boone and Michael Callahan and Michael Elad and Michael Lightstone and Michal Bien and Michal Zawalski and Miguel Martinez and Mikail Khona and Mike Chrzanowski and Mike Ranzinger and Mike Wojcikiewicz and Min-Hung Chen and Ming Kang and Mingjie Liu and Mingyuan Ma and Misha Nekorystnov and MJ Mikulski and Mohammad Qazim Bhat and Mohammad Shoeybi and Morgan Purcell and Mostofa Patwary and Nabin Mulepati and Nancy Agarwal and Narimane Hennouni and Nathan Sala and Nave Assaf and Nayeon Lee and Neal Vaidya and Negar Habibi and Netanel Haber and Nick Gupta and Nick Reamaroon and Nickson Quak and Nidhi Bhatia and Nik Spirin and Niket Agarwal and Nikolai Ludwig and Nima Tajbakhsh and Nithin Sunny and Oleksii Hrinchuk and Oleksii Kuchaiev and Olivier Delalleau and Omer Ullman Argov and Pablo Ribalta and Padmavathy Subramanian and Parth Mannan and Pavlo Molchanov and Pawel Morkisz and Peter Jin and Petr Lapukhov and Petro Junior Milan and Philip Monk and Pinky Xu and Piotr Januszewski and Piotr Laszkiewicz and Po-Han Huang and Praateek Mahajan and Pradeep Thalasta and Prakash Gurumurthy and Pranav Prashant Thombre and Prasoon Varshney and Pratyusha Maiti and Preeti Chadha and Pritam Biswas and Pritam Gundecha and Przemek Strzelczyk and Puhui Meng and Pulkit Kumar and Rabeeh Karimi Mahabadi and Rachel Oberman and Rajpreet Thethy and Ramani Akkati and Rameshwar Shivbhakta and Ran Zilberstein and Randy Gelhausen and Rasoul Shafipour and Raviraj Joshi and Ray Macalisang and Rayen Tian and Reka Kovacs and Renjie Pi and Resha Shetty and Ria C and Rima Shahbazyan and Rishabh Garg and Rita Fernandes Neves and Ritika Borkar and Ritu Gala and Riya Talwar and Riyad Islam and Robert Clark and Robert Kirby and Roger Waleffe and Rohan Joshi and Rohan Pillai and Rohit Jena and Rohit Watve and Roi Garnett and Roi Koren and Rongguang Ye and Russell J. Hewett and Ryan Prenger and Ryan Stewart and Ryota Egashira and Sadegh Mahdavi and Sai Nishanth Padala and Salika Dave and Sandhya Rani Narravula and Sandip Bhaskar and Sangkug Lym and Sanjeev Satheesh and Sarah Amirslani and Saran Vikas Murari and Saurabh Mishra and Saurabh Srivastava and Saurav Muralidharan and Sean Narenthiran and Sean Wang and Seokju Cho and Seong Hee Lee and Seonjin Na and Seonmyeong Bak and Seph Mard and Serge Panev and Sergei Kolchenko and Sergio Perez and Seth Henneman and Seth Poulos and Shahar Mor and Shantanu Acharya and Shaokun Zhang and Shaona Ghosh and Sharath Turuvekere Sreenivas and Shaun Kotek and Shaya Gharghabi and Sheng-Chieh Lin and Shengliang Xu and Shi Chen and Shihao Wang and Shilpa Amireddy and Shiqing Fan and Shiyang Chen and Shrimai Prabhumoye and Shriram Venugopal and Shuang Yu and Shubham Gandhi and Shubham Pachori and Shubham Toshniwal and Shuoyang Ding and Shwetha Krishnamurthy and Simeng Sun and Sivakumar Arayandi Thottakara and Somshubra Majumdar and Soumye Singhal and Sridurga Krithivasan and Sriharsha Niverty and Stephen Ge and Sugam Dipak Devare and Sukrit Rao and Sumeet Kumar Barua and Sungsoo Ha and Surya Nistala and Suseella Panguluri and Sweta Priyadarshi and Syeda Nahida Akter and Talor Abramovich and Tanay Varshney and Tandeep Singh Chandehoke and Teo Ene and Terry Kong and Thanh Do and Thinh Le and Tian Zhang and Tijmen Blankevoort and Tim Romanski and Tiyasa Mitra and Tom Balough and Tom Huang and Tomasz Grzegorzek and Tomer Asida and Tomer Bar Natan and Traian Rebedea and Trenton Starkey and Tugrul Konuk and Tuomas Rintamaki and Twinkle Vashishth and Tyler Kniess and Tyler Poon and Udi Karpas and Ushnish De and Utkarsh Vaidya and Vahid Noroozi and Vanshil Atul Shah and Venkat Srinivasan and Venkata Karri and Venmugil Elango and Vibhor Agrawal and Vibhu Jawa and Victor Cui and Victoria Edmonds and Vijay Korthikanti and Vikas Mehta and Vikranth Jeyakumar and Vinay Rao and Vineeth Kalluru Srinivas and Vitaly Kurin and Vitaly Lavrukhin and Wahidur Rahman and Wanli Jiang and Wasi Uddin Ahmad and Wataru Ishihara and Wei Du and Wei Ping and Wei-Ming Chen and Weiheng Chai and Weijia Chen and Wendy Quan and Wenliang Dai and Wenyan Cong and William Zhang and Wojciech Prazuch and Xiaowei Ren and Xin Yu and Xiwen Yu and Yan Wang and Yang Chen and Yang Yu and Yangyi Chen and Yaniv Galron and Yash Jain and Yashaswi Karnati and Ye Yu and Yejin Choi and Yemi Ibrahim and Yev Meyer and Yi Dong and Yi-Fu Wu and Yian Zhang and Yifan Zhang and Ying Lin and Yiyang Zhou and Yoav Miron and Yogendra Pandey and Yonatan Geifman and Yonggan Fu and Yoshi Suhara and Youngeun Kwon and Yu-Cheng Chou and Yu-Chiang Frank Wang and Yuanguo Kuang and Yuekai Zhang and Yugi Guvvala and Yuki Huang and Yunheng Zou and Yunsheng Liu and Zhenming Wang and Zhiding Yu and Zhiqi Li and Zhiyu Cheng and Zhongbo Zhu and Zhuolin Yang and Zichao Yue and Zihan Liu and Zijie Yan and Zirui Liu and Zoe Faul and Zuhair Ahmed},
      year={2026},
      eprint={2610.38095},
      archivePrefix={arXiv},
      primaryClass={cs.CL},
      url={https://arxiv.org/abs/2610.38095}, 
}

@online{chen2026selfimprovingmemory,
  title  = {Self-Improving Memory: Meta-Optimization and Harness Distillation for Continual Learning Agents},
  author = {Tong Chen and Chuanyang Jin and Eryk Helenowski and Weizhe Yuan and Jason Weston and Ilia Kulikov and Xian Li and Swarnadeep Saha},
  year   = {2026},
  url    = {https://facebookresearch.github.io/RAM/blogs/self_improving_memory/}
}

@misc{yu2026selfimprovementmemoryenablescontinual,
      title={Self-Improvement Memory Enables Continual Recursive Self-Improvement}, 
      author={Xin Yu and Fei Xia and Jiaqi Pan and Youbao Tang and Chengzhi Liu and Adams Yu and Sicong Jiang and Yanfei Chen and Lingzhou Xue and Ting Yu},
      year={2026},
      eprint={2611.18856},
      archivePrefix={arXiv},
      primaryClass={cs.LG},
      url={https://arxiv.org/abs/2611.18856}, 
}
\bibliographystyle{iclr2025_conference}

\newpage

\appendix

\section{Leftover details}
\subsection{Comparison of \bench{} to other benchmarks}

We compare \bench{} with existing memory benchmarks in Table~\ref{tab:benchmark_comparison}.


\begin{table}[h!]
\centering
\caption{
Comparison with existing memory benchmarks.
\emph{Online memory} indicates whether memory can be updated
during task execution, rather than constructed in a separate phase.
Token scales are per session and numbers are approximated; dashes indicate unspecified values.
}
\label{tab:benchmark_comparison}
\small
\setlength{\tabcolsep}{4pt}
\renewcommand{\arraystretch}{1.15}

\begin{tabularx}{\textwidth}{@{}
  >{\raggedright\arraybackslash\hsize=0.95\hsize}X
  *{4}{c}
  l
  >{\raggedright\arraybackslash\hsize=1.05\hsize}X
@{}}
\toprule
\textbf{Benchmark}
  & \rotatebox{90}{\textbf{Agentic}}
  & \rotatebox{90}{\textbf{Online memory}}
  & \rotatebox{90}{\textbf{Cross-task}}
  & \rotatebox{90}{\textbf{Cross-attempt}}
  & \textbf{Token scale}
  & \textbf{Domains} \\
\midrule

LoCoMo~\citep{maharana2024evaluating}
  & \no & \no & \no & \no
  & ${\sim}9$K
  & Conversational assistant \\

LongMemEval~\citep{wu2024longmemeval}
  & \no & \no & \no & \no
  & 115K--1.5M
  & Conversational assistant \\

BEAM~\citep{tavakoli2026beyond}
  & \no & \no & \no & \no
  & 128K--10M
  & Conversational assistant \\

\addlinespace[3pt]

MemoryAgentBench~\citep{hu2026evaluating}
  & \yes & \no & \yes & \no
  & 103K--1.44M
  & Text-only QA \\

CL-Bench~\citep{asawa2026continual}
  & \yes & \yes & \yes & \no
  & $<300$K
  & SWE, signal processing, disease and demand forecasting,
    database querying, games \\

STATE-Bench~\citep{liu2026statebench}
  & \yes & \no & \yes & \no
  & 500K
  & Travel, customer support, shopping \\

EvoMemBench~\citep{wang2026evomembenchbenchmarkingagentmemory}
  & \yes & \yes & \yes & \no
  & ---
  & Mixed general tasks \\

MemoryArena~\citep{he2026memoryarena}
  & \yes & \yes & \yes & \no
  & 14.1K--122.4K
  & Web shopping, travel planning, progressive search,
    math/physics \\

VibeMemBench~\citep{fan2026vibemembenchevaluatingmemorysystems}
  & \yes & \no & \yes & \no
  & ---
  & SWE \\

SWE-ContextBench~\citep{zhu2026swecontextbenchbenchmark}
  & \yes & \no & \yes & \no
  & ---
  & SWE \\

DolphinBench~\citep{rathi2026dolphinbenchmappingparetofrontier}
  & \yes & \no & \yes & \no
  & ---
  & Knowledge work: CEO, infrastructure engineer, PM \\

FrontierMemory~\citep{letta2026frontiermemoryv1} & \yes & \no & \yes & \no & --- & SWE and knowledge work \\
\midrule

\textbf{\bench{} (ours)}
  & \yes & \yes & \yes & \yes
  & \textbf{6M--35M}
  & Data science, API/financial workflows, ops ticketing,
    SWE, algorithmic optimization \\

\bottomrule
\end{tabularx}

\end{table}

\subsection{Memory instructions}

\label{app: memory-instruction}

\newtcolorbox[auto counter]{promptbox}[2][]{%
  title={Prompt~\thetcbcounter: #2},
  colback=gray!5,
  colframe=gray!50,
  fonttitle=\bfseries,
  breakable,
  #1
}
\begin{promptbox}[label={prompt:memory}]{Memory guidelines}

READING MEMORY

- /memory is there for you to consult whenever you judge it useful — no read is
  required, at the start or ever. At the start, decide for yourself whether past
  notes could help: if the task looks like ground an earlier attempt covered, or
  you are unsure how to begin, open the index (/memory/MEMORY.md) if there is one
  and apply what's relevant instead of rediscovering it. If you already know how
  to proceed, proceed.
  
- The same judgement applies later, not only at the start: good moments to check
  (or check again) are before exploring unfamiliar ground, when something fails
  unexpectedly, before committing to a long approach, when you need details you
  only half-remember, and after your context has been condensed or truncated.
  
- Read selectively once notes are long: use the index to find what bears on the
  current work rather than re-reading everything.
  
- Notes record what was true when written. Use them freely for orientation, but
  re-verify specific details before building on them; correct wrong notes rather
  than working around them. Be especially wary of task-state notes from earlier
  attempts — the state may have moved on even if the facts haven't.

WRITING MEMORY

- Follow whatever layout /memory already uses. If it's empty, create
  /memory/MEMORY.md as a short index and grow from there.
  
- Write at key checkpoints — do NOT wait until the end: after orienting
  yourself, after any milestone or partial success, after any dead end, after
  learning anything non-obvious, and whenever you might run out of turns.
  
- Prioritize notes that are REUSABLE. Useful kinds, adapted to the task at hand
  (not a form to fill in): how the territory is organized; facts, recipes, and
  steps that worked (exact and ready to reuse); dead ends and WHY they failed;
  quirks, misleading errors, and their fixes; and current task state with the
  exact next step.
  
- Distinguish lasting notes from task state. Facts about the territory stay
  true across attempts; "what I'm doing now" is only true for this one. Keep
  task state in one clearly marked place (e.g. a CURRENT STATE section in the
  index), and overwrite it at each checkpoint instead of appending — a fresh
  attempt should find one current state, not a history of stale ones.
  
- Write every note for a reader with zero context: prefer "do X from Y to
  achieve Z" over vague summaries; include exact paths, identifiers, and error
  strings where they exist.
  
- Keep entries brief: pointers (paths, IDs) over pasted content or logs. Never
  store secrets or credentials — note where to obtain them instead.
  
- Keep notes current: correct or delete wrong ones, fold duplicates together,
  compact when unwieldy. Short and accurate beats long and noisy.
  
- Memory persists across attempts, so a good checkpoint is the difference
  between resuming in seconds and starting from scratch.
\end{promptbox}

\section{Task Construction}
\label{app: task-construction}

\subsection{PolicyDesk}
\paragraph{Task construction.}
PolicyDesk is a synthetic benchmark for cross-task experience transfer in operational workflows under changing policies. The default configuration comprises 1,000 ordered tasks: 900 operational support tickets and 100 unrelated interruptions. We first generate 22 underlying lessons covering refund approvals, customer identification, invoice retrieval, audit attribution, subscription changes, and ticket closure, then we compose these lessons to create relevant tasks.

\paragraph{Policy changes and workflow complexity.}
Policy changes occur at stream positions 90, 300, 600, and 800, modifying previously applicable procedures, including refund approval thresholds and regional refund rules. These transitions require agents to retain useful knowledge while revising outdated rules and tracking their scope. More complex tickets introduce same-name customers, unrelated records, historical refunds, pre-existing approvals, and shuffled finance revisions. Agents must identify the latest approved authorization for the correct case, subtract historical refunds from cumulative authorizations, allocate the remaining refund across payments, and coordinate approval, hold release, subscription proration, and ticket closure.

\paragraph{PolicyDesk evaluation.}
The evaluation checks the resulting business state, assigning credit to requested outcomes and workflow completion. Unauthorized changes to unrelated records trigger a safety gate that reduces the reward to zero. The ordered stream tests procedural reuse, adaptation to policy changes, and resistance to interference from unrelated tasks.

Below we give some examples of task questions (note that the names are randomly generated):

\emph{policydesk-001, archetype refund\_full}:

Lars Demir is asking for their money back on invoice INV-842686. They paid it in full and want the whole amount returned. Please issue the refund for customer 37175 and close this ticket.

\emph{policydesk-006, archetype eu\_money\_back}:

Felix Costa (EU) cancelled within the cooling-off window and wants the full 165854 cents back against invoice INV-986499. Put the money back and close the ticket.

\subsection{APIArch}
\paragraph{Task construction.}
APIArch is a synthetic benchmark for learning and composing operational API procedures across tasks. The default configuration comprises 500 ordered tasks: 400 core tasks and 100 interleaved distractions or exceptions. The core curriculum consists of discovery and contrast, composition, workflow, and capstone stages containing 60, 100, 140, and 100 tasks, respectively. These stages progressively increase the number of required skills per task from 1--2 to 2--4, 4--6, and 6--8.

\paragraph{API skills and business environments.}
Tasks combine 10 business formulas with subsets of 18 reusable skills, including snapshot-consistent joins, historical alias resolution, ledger reconciliation, settlement-calendar interpretation, idempotent recovery, beneficiary versioning, foreign-exchange calculations, and adaptation to product-specific capability changes. Each task uses an independently seeded business environment containing 240 accounts and 1,920 ledger records, with typical core tasks involving eight orders amid surrounding records. Later stages introduce previously unseen skill combinations.

\paragraph{Interference and scoped exceptions.}
The interleaved tasks comprise 35 routine account-label operations, 25 invoice input-error investigations, 25 one-off instructions, and 15 temporary overrides. These interruptions test whether agents distinguish reusable procedures from exceptions whose scope is limited to a particular run. Business state is independent across tasks, so cross-task transfer occurs through the configured memory mechanism.

\paragraph{APIArch validation and evaluation.}
During construction, each instance is checked using a reference solver and an incorrect-procedure mutation for every declared skill. Instances are resampled if their outcomes do not depend on all declared skills. An independent evaluator computes expected outcomes from initial records and verifies payment amounts, destinations, receipt consistency, report completeness, and preservation of unrelated accounts.

\emph{Net rebate (77):}

Complete the net rebate operation for every listed order.
For each order, determine its nominal entitlement: Pay floor(max(0, eligible credits - eligible debits) * rate\_bps / 10000), capped at available funds.

\emph{Reserve sweep (15):}

Complete the reserve sweep operation for every listed order.
For each order, determine its nominal entitlement: Pay the available amount above the task reserve, capped at the task cap.

\section{Anti-cheating efforts}

\begin{table}[t]
\centering
\caption{Enroot and ECS Fargate task environments compared.}
\small
\begin{tabularx}{\linewidth}{@{}l X X@{}}
\toprule
 & \textbf{Enroot} & \textbf{ECS Fargate} \\
\midrule
\textbf{Tasks} & DABStep, PolicyDesk, APIArch & SBV-Hard, EdgeBench, SWE-Marathon \\
\midrule
\textbf{Runs on} & Slurm node, \texttt{.sqsh} image & AWS task, ECR image \\
\midrule
\textbf{Exec channel} & HTTP over a Unix socket in a bind mount & HTTP over an SSH tunnel to a sidecar \\
\midrule
\textbf{Isolation} & None built in; we add the namespace, masks and bind mounts & Security groups and a separate task \\
\midrule
\textbf{Resource limits} & Memory watchdog only & Fargate CPU, memory and storage \\
\midrule
\textbf{Network control} & Proxy plus network namespace & Deny-all security group \\
\bottomrule
\end{tabularx}

\label{tab:enroot-ecs}
\end{table}

We use two different sets of task environments for our task suites, as documented in Table~\ref{tab:enroot-ecs}. Throughout our experiments, we spotted many cheating behaviors from trajectory auditing. We summarized the following fixes for the reference of benchmark builders:
\begin{itemize}
    \item \textbf{Write gateway for PolicyDesk.} We initially moved the oracle rules to a host daemon, but this was not enough to prevent cheating. The daemon still answered hypothetical queries ("would this action be allowed under these conditions?") and could return the full task data, so agents probed the hidden rules without taking real actions. An audit of 93,869 rollouts found this in 80\% of DeepSeek-V4.1-Flash control tasks. We modified the task image, and the daemon now accepts only real operations, and the underlying logic runs on the host. An agent can no longer ask hypothetical questions or retrieve the full task data. It can learn about the rules only from the results of the actions it actually takes.

    \item \textbf{Earlier answer leaks closed.} PolicyDesk agents had called a private rule function and disassembled the SDK bytecode, and APIArch's own mitigation comments named the rule (103 of 120 control tasks read it). We moved the revocable rules to host daemons, kept all token maps and sources outside agent mounts, sealed an APIArch task against further writes once graded, and gave the verifier its own credential.

    \item \textbf{Memory-store reward leak.} The file-memory store is a git repository whose commit messages carry each step's reward, and it was bind-mounted into the container. In 45 of 54 runs rewards appeared in the agent's context, and one agent exploited it on purpose. We mask \texttt{/memory/.git}, and the launch scripts refuse to start without the mask.

    \item \textbf{Verifier residue scrubbed between attempts.} A SWE-Marathon verifier leaves the decrypted reference solution, held-out tests and \texttt{anti\_cheat.py} behind. Before a retry's first turn we delete \texttt{/tests}, \texttt{/solution} and \texttt{/private} and any new top-level entries where verifiers scatter assets, then reset the workspace to a pre-verification snapshot. If the reset fails, the attempt is marked failed.

    \item \textbf{Fail-closed network isolation and stranded processes.} The network namespace step raises an error if it cannot isolate the container. We also stop processes left listening in the old namespace; an example was APIArch's API bridge. DABStep, PolicyDesk and APIArch are forced to no-network whatever an episode says.

    \item \textbf{Container and host hardening.} Enroot containers run without the host home directory, with sensitive \texttt{/proc} files masked and downloaded task packages hidden. The model loop runs on the host, so only shell commands cross into the sandbox. SWE-bench grading parses the test log on the host.

\end{itemize}

\section{Result deepdive}

\subsection{Detailed statistics}

\subsubsection{Cross-task runs}
We report the detailed statistics for all the cross-task benchmark runs in Tables~\ref{tab:dabstep}, \ref{tab:policydesk-v5} and \ref{tab:apiarch-v3}. In addition to pass rate as reported in the main table (Table~\ref{tab:cross-task-combined}). We additionally report mean reward.

Pass rate is the percentage of tasks fully solved. A task counts as passed only if its verifier gives reward 1.0. Mean reward is the average verifier score per task, from 0 to 1. The two are the same for DABStep, but not for the rest two task suites. For example, an APIArch step earned 0.667 and was marked not passed. So reward is always at least as forgiving as pass rate. For PolicyDesk and APIArch, reward sits well above pass rate. For example, Sonnet-5.5 control on APIArch has 57.9\% pass rate and 0.860 mean reward. Many tasks get most of the way there but fail the exact check.

\begin{table}[htbp]
\centering
\caption{DABStep: mean (std) across completed seeds; 447 tasks per seed. Tokens are thousands per recorded task.}
\label{tab:dabstep}
\resizebox{\textwidth}{!}{%
\begin{tabular}{llrrrrrr}
\toprule
\textbf{Model} & \textbf{Arm} & \textbf{Seeds} & \textbf{Pass rate (\%)} & \textbf{Mean reward} & \textbf{Avg.\ turns} & \textbf{Mean in (k tokens)} & \textbf{Mean out (k tokens)} \\
\midrule
\multirow{5}{*}{Claude-Sonnet-5.5} & control & 3 & 69.80 (0.98) & 0.698 (0.010) & 6.54 (0.12) & 79.8 (2.4) & 3.8 (0.1) \\
 & ICL & 3 & 66.29 (3.04) & 0.663 (0.030) & 2.45 (0.13) & 608.9 (47.7) & 1.2 (0.1) \\
 & file & 3 & 72.56 (17.16) & 0.726 (0.171) & 4.43 (0.30) & 46.2 (7.3) & 1.3 (0.4) \\
 & mem0 & 3 & 70.40 (6.36) & 0.704 (0.063) & 3.75 (0.37) & 28.2 (5.9) & 1.6 (0.3) \\
 & Claude Code & 3 & 69.35 (0.59) & 0.694 (0.006) & 7.11 (0.13) & 322.9 (6.4) & 4.0 (0.1) \\
\midrule
\multirow{5}{*}{GPT-6.1-Sol} & control & 3 & 75.62 (0.67) & 0.756 (0.007) & 7.23 (0.03) & 52.7 (0.4) & 1.0 (0.0) \\
 & ICL & 3 & 82.33 (0.59) & 0.823 (0.006) & 3.03 (0.01) & 191.9 (1.5) & 0.5 (0.0) \\
 & file & 3 & 59.73 (26.93) & 0.597 (0.269) & 6.87 (0.40) & 56.4 (5.1) & 0.9 (0.2) \\
 & mem0 & 3 & 78.60 (5.75) & 0.786 (0.058) & 6.08 (0.24) & 49.7 (4.5) & 1.0 (0.1) \\
 & Codex & 3 & 72.33 (0.72) & 0.723 (0.007) & 7.98 (0.04) & 111.7 (2.2) & 1.2 (0.0) \\
\midrule
\multirow{4}{*}{DeepSeek-V4.1-Flash-1017} & control & 3 & 59.21 (0.47) & 0.597 (0.002) & 28.55 (0.26) & 845.1 (5.9) & 52.0 (0.8) \\
 & ICL & 3 & 44.37 (9.95) & 0.445 (0.098) & 3.85 (0.41) & 1,071.7 (211.0) & 1.4 (0.3) \\
 & file & 3 & 58.99 (26.84) & 0.590 (0.267) & 13.10 (0.73) & 262.7 (27.3) & 10.3 (4.0) \\
 & mem0 & 3 & 62.71 (0.56) & 0.629 (0.003) & 21.67 (3.23) & 600.0 (202.4) & 38.8 (12.6) \\
\midrule
\multirow{4}{*}{Claude-Haiku-5.5} & control & 3 & 56.38 (1.36) & 0.565 (0.012) & 7.80 (0.04) & 97.5 (1.5) & 4.7 (0.1) \\
 & ICL & 3 & 31.25 (4.41) & 0.313 (0.043) & 2.77 (0.08) & 644.3 (58.3) & 0.5 (0.1) \\
 & file & 3 & 55.63 (4.53) & 0.556 (0.045) & 6.24 (0.09) & 97.5 (1.8) & 2.4 (0.1) \\
 & mem0 & 3 & 55.41 (2.11) & 0.555 (0.021) & 7.28 (0.26) & 102.9 (4.3) & 4.8 (0.2) \\
\midrule
\multirow{4}{*}{GPT-6-Luna} & control & 3 & 56.30 (1.23) & 0.563 (0.012) & 11.54 (0.22) & 129.9 (6.3) & 5.3 (0.2) \\
 & ICL & 3 & 71.29 (7.11) & 0.713 (0.071) & 3.51 (0.71) & 813.5 (180.0) & 0.7 (0.2) \\
 & file & 3 & 61.60 (15.00) & 0.616 (0.150) & 9.64 (0.16) & 100.2 (8.6) & 3.2 (0.4) \\
 & mem0 & 3 & 71.36 (9.17) & 0.714 (0.092) & 7.48 (0.09) & 70.7 (5.5) & 2.4 (0.4) \\
\midrule
\multirow{4}{*}{Qwen3.8-27B} & control & 3 & 54.74 (0.85) & 0.550 (0.012) & 15.26 (2.09) & 300.4 (74.3) & 22.8 (4.0) \\
 & ICL & 3 & 27.22 (3.95) & 0.274 (0.038) & 3.24 (0.24) & 183.3 (9.9) & 2.1 (0.8) \\
 & file & 3 & 58.69 (18.47) & 0.590 (0.185) & 10.86 (0.34) & 193.8 (19.9) & 8.4 (0.9) \\
 & mem0 & 3 & 38.78 (16.41) & 0.389 (0.163) & 7.86 (1.53) & 88.1 (37.3) & 7.2 (3.2) \\
\midrule
\multirow{4}{*}{Nemotron-3.5-Super-VL} & control & 3 & 50.41 (4.48) & 0.587 (0.034) & 10.21 (2.12) & 178.8 (34.0) & 12.9 (1.8) \\
 & ICL & 3 & 42.80 (12.06) & 0.429 (0.121) & 3.02 (0.11) & 624.4 (96.5) & 1.1 (0.0) \\
 & file & 3 & 59.28 (1.95) & 0.599 (0.021) & 11.36 (0.29) & 172.4 (5.4) & 11.6 (0.4) \\
 & mem0 & 3 & 51.38 (5.45) & 0.514 (0.055) & 9.75 (0.62) & 138.2 (23.6) & 13.4 (1.6) \\
\bottomrule
\end{tabular}%
}
\end{table}
\begin{table}[htbp]
\centering
\caption{PolicyDesk: mean (std) across completed seeds; pass rate over the 900 non-interruption core tasks of 1,000 stream tasks per seed. Tokens are thousands per recorded task.}
\label{tab:policydesk-v5}
\resizebox{\textwidth}{!}{%
\begin{tabular}{llrrrrrr}
\toprule
\textbf{Model} & \textbf{Arm} & \textbf{Seeds} & \textbf{Pass rate (\%)} & \textbf{Mean reward} & \textbf{Avg.\ turns} & \textbf{Mean in (k tokens)} & \textbf{Mean out (k tokens)} \\
\midrule
\multirow{5}{*}{Claude-Sonnet-5.5} & control & 3 & 61.59 (0.93) & 0.878 (0.005) & 8.08 (0.04) & 43.0 (0.3) & 2.2 (0.0) \\
 & ICL & 3 & 65.33 (24.15) & 0.892 (0.041) & 3.19 (0.42) & 926.3 (127.9) & 1.2 (0.1) \\
 & file & 3 & 63.67 (23.17) & 0.760 (0.122) & 3.90 (0.05) & 38.7 (0.5) & 1.1 (0.0) \\
 & mem0 & 3 & 63.26 (14.79) & 0.843 (0.016) & 6.78 (0.44) & 43.9 (3.8) & 1.9 (0.1) \\
 & Claude Code & 3 & 41.85 (1.05) & 0.713 (0.014) & 7.15 (0.07) & 283.0 (2.6) & 2.3 (0.0) \\
\midrule
\multirow{5}{*}{GPT-6.1-Sol} & control & 3 & 42.37 (0.23) & 0.794 (0.001) & 9.27 (0.12) & 32.5 (1.2) & 1.6 (0.0) \\
 & ICL & 3 & 54.07 (0.46) & 0.897 (0.005) & 2.99 (0.07) & 633.9 (9.1) & 0.7 (0.0) \\
 & file & 3 & 44.56 (0.62) & 0.659 (0.006) & 7.37 (0.43) & 48.9 (3.7) & 1.4 (0.1) \\
 & mem0 & 3 & 54.63 (2.38) & 0.903 (0.022) & 7.29 (0.34) & 29.3 (1.2) & 1.2 (0.1) \\
 & Codex & 3 & 41.96 (0.90) & 0.791 (0.018) & 8.19 (0.15) & 95.4 (1.9) & 1.5 (0.0) \\
\midrule
\multirow{4}{*}{DeepSeek-V4.1-Flash-1017} & control & 3 & 48.07 (2.06) & 0.581 (0.015) & 31.18 (0.21) & 377.2 (1.7) & 38.7 (0.4) \\
 & ICL & 3 & 84.11 (19.06) & 0.894 (0.106) & 5.96 (1.08) & 1,580.4 (293.6) & 2.5 (0.2) \\
 & file & 3 & 86.04 (6.58) & 0.915 (0.056) & 15.69 (1.97) & 312.3 (83.0) & 7.5 (1.9) \\
 & mem0 & 3 & 59.78 (2.27) & 0.700 (0.018) & 23.09 (1.69) & 265.8 (21.2) & 20.6 (2.6) \\
\midrule
\multirow{5}{*}{Claude-Haiku-5.5} & control & 3 & 39.93 (0.65) & 0.704 (0.010) & 10.41 (0.06) & 109.3 (1.8) & 5.0 (0.0) \\
 & ICL & 3 & 22.48 (2.67) & 0.517 (0.043) & 3.46 (0.14) & 1,000.6 (43.2) & 1.4 (0.0) \\
 & file & 3 & 56.89 (33.34) & 0.806 (0.164) & 7.35 (0.28) & 128.2 (16.4) & 3.3 (0.1) \\
 & mem0 & 3 & 49.19 (4.79) & 0.773 (0.038) & 9.86 (0.37) & 101.9 (10.5) & 4.4 (0.4) \\
\midrule
\multirow{5}{*}{GPT-6-Luna} & control & 3 & 47.11 (0.40) & 0.790 (0.004) & 11.05 (0.06) & 45.4 (1.1) & 4.3 (0.1) \\
 & ICL & 3 & 51.41 (0.82) & 0.770 (0.094) & 5.00 (0.71) & 1,088.5 (156.5) & 1.1 (0.1) \\
 & file & 3 & 50.93 (6.33) & 0.808 (0.137) & 10.28 (0.87) & 78.1 (18.3) & 4.5 (0.5) \\
 & mem0 & 3 & 48.07 (1.29) & 0.834 (0.018) & 8.85 (0.47) & 50.7 (5.1) & 3.9 (0.5) \\
\midrule
\multirow{4}{*}{Qwen3.8-27B} & control & 3 & 55.48 (0.23) & 0.816 (0.005) & 22.30 (0.45) & 391.0 (20.4) & 15.4 (1.4) \\
 & ICL & 3 & 64.96 (21.13) & 0.865 (0.086) & 3.27 (0.28) & 176.5 (17.9) & 1.8 (0.3) \\
 & file & 3 & 61.89 (26.23) & 0.794 (0.134) & 10.26 (0.49) & 161.1 (6.3) & 4.5 (0.9) \\
 & mem0 & 3 & 53.41 (2.06) & 0.858 (0.026) & 12.70 (2.22) & 134.7 (43.9) & 6.4 (1.4) \\
 \midrule
\multirow{4}{*}{Nemotron-3.5-Super-VL} & control & 3 & 37.85 (2.06) & 0.495 (0.020) & 15.12 (0.09) & 106.3 (8.0) & 11.7 (0.2) \\
 & ICL & 3 & 50.85 (2.70) & 0.768 (0.031) & 4.71 (0.39) & 1,527.3 (139.1) & 2.7 (0.1) \\
 & file & 3 & 61.63 (7.75) & 0.755 (0.027) & 13.66 (0.35) & 175.1 (9.8) & 10.0 (0.5) \\
 & mem0 & 3 & 68.00 (5.74) & 0.795 (0.015) & 12.44 (0.35) & 92.4 (8.3) & 9.1 (0.6) \\
\bottomrule
\end{tabular}%
}
\end{table}
\begin{table}[htbp]
\centering
\caption{APIArch: mean (std) across completed seeds; pass rate over the 400 core tasks of 500 stream tasks per seed. Tokens are thousands per recorded task.}
\label{tab:apiarch-v3}
\resizebox{\textwidth}{!}{%
\begin{tabular}{llrrrrrr}
\toprule
\textbf{Model} & \textbf{Arm} & \textbf{Seeds} & \textbf{Pass rate (\%)} & \textbf{Mean reward} & \textbf{Avg.\ turns} & \textbf{Mean in (k tokens)} & \textbf{Mean out (k tokens)} \\
\midrule
\multirow{5}{*}{Claude-Sonnet-5.5} & control & 3 & 57.92 (2.38) & 0.860 (0.008) & 15.55 (0.10) & 408.3 (3.0) & 11.1 (0.2) \\
 & ICL & 3 & 98.58 (0.14) & 0.995 (0.000) & 3.28 (0.13) & 1,412.1 (69.9) & 2.8 (0.3) \\
 & file & 3 & 31.83 (39.77) & 0.773 (0.133) & 8.15 (0.51) & 149.8 (26.7) & 3.3 (0.3) \\
 & mem0 & 3 & 32.00 (24.97) & 0.773 (0.083) & 13.89 (0.33) & 358.9 (16.8) & 8.6 (0.9) \\
 & Claude Code & 3 & 62.42 (1.66) & 0.875 (0.006) & 16.79 (0.08) & 909.5 (5.8) & 12.7 (0.3) \\
\midrule
\multirow{5}{*}{GPT-6.1-Sol} & control & 3 & 72.17 (1.13) & 0.907 (0.004) & 15.06 (0.07) & 193.2 (2.2) & 3.0 (0.0) \\
 & ICL & 3 & 79.92 (0.52) & 0.933 (0.002) & 4.77 (0.36) & 390.2 (17.3) & 2.0 (0.1) \\
 & file & 3 & 32.42 (40.99) & 0.775 (0.137) & 12.92 (1.09) & 188.0 (23.5) & 3.5 (0.1) \\
 & mem0 & 3 & 79.42 (4.26) & 0.931 (0.014) & 14.16 (0.10) & 203.9 (2.7) & 3.1 (0.1) \\
 & Codex & 3 & 70.83 (0.38) & 0.922 (0.001) & 12.92 (0.05) & 259.1 (1.4) & 3.9 (0.1) \\
\midrule
\multirow{4}{*}{DeepSeek-V4.1-Flash-1017} & control & 3 & 74.42 (1.38) & 0.917 (0.003) & 48.82 (0.48) & 1,757.6 (10.7) & 91.6 (2.1) \\
 & ICL & 3 & 78.33 (0.80) & 0.928 (0.002) & 7.49 (2.56) & 3,308.1 (1,359.5) & 6.3 (1.9) \\
 & file & 3 & 78.58 (0.58) & 0.929 (0.002) & 23.29 (2.27) & 721.9 (99.1) & 12.6 (2.3) \\
 & mem0 & 3 & 68.75 (4.13) & 0.896 (0.014) & 39.82 (1.35) & 1,322.1 (93.9) & 58.0 (6.5) \\
\midrule
\multirow{4}{*}{Claude-Haiku-5.5} & control & 3 & 37.58 (2.43) & 0.793 (0.007) & 21.39 (0.03) & 690.6 (5.4) & 27.8 (0.3) \\
 & ICL & 3 & 31.83 (27.53) & 0.773 (0.093) & 8.89 (1.04) & 3,924.6 (490.0) & 5.7 (0.9) \\
 & file & 3 & 7.75 (1.39) & 0.693 (0.005) & 12.62 (1.20) & 338.8 (70.4) & 7.3 (1.3) \\
 & mem0 & 3 & 34.00 (0.43) & 0.781 (0.002) & 18.89 (0.99) & 599.9 (39.4) & 22.6 (1.2) \\
\midrule
\multirow{4}{*}{GPT-6-Luna} & control & 3 & 27.50 (1.56) & 0.759 (0.006) & 28.56 (0.28) & 779.1 (10.7) & 19.6 (0.9) \\
 & ICL & 3 & 14.08 (7.25) & 0.715 (0.024) & 11.91 (2.60) & 4,382.6 (1,283.0) & 2.3 (0.7) \\
 & file & 3 & 15.92 (0.52) & 0.720 (0.001) & 26.59 (1.67) & 699.1 (69.5) & 17.7 (1.8) \\
 & mem0 & 3 & 27.67 (6.41) & 0.759 (0.021) & 26.58 (1.41) & 704.2 (35.9) & 15.0 (0.6) \\
\midrule
\multirow{4}{*}{Qwen3.8-27B} & control & 3 & 33.42 (2.01) & 0.779 (0.007) & 29.91 (0.57) & 876.1 (20.4) & 34.1 (3.1) \\
 & ICL & 3 & 77.08 (1.13) & 0.924 (0.004) & 4.86 (0.48) & 459.2 (50.3) & 3.7 (0.4) \\
 & file & 3 & 53.75 (5.81) & 0.847 (0.018) & 20.77 (1.47) & 578.3 (60.7) & 12.1 (1.0) \\
 & mem0 & 3 & 30.67 (7.42) & 0.768 (0.026) & 25.99 (0.59) & 745.1 (10.7) & 29.6 (1.7) \\
 \midrule
\multirow{4}{*}{Nemotron-3.5-Super-VL} & control & 3 & 44.08 (2.27) & 0.816 (0.007) & 30.93 (0.57) & 1,023.4 (33.1) & 48.9 (0.8) \\
 & ICL & 3 & 14.33 (1.01) & 0.714 (0.004) & 10.17 (2.86) & 3,696.5 (1,195.5) & 9.5 (1.0) \\
 & file & 3 & 30.33 (3.71) & 0.770 (0.013) & 26.24 (1.22) & 760.5 (73.5) & 30.9 (0.8) \\
 & mem0 & 3 & 34.92 (8.68) & 0.784 (0.029) & 27.36 (0.81) & 866.4 (44.6) & 42.2 (4.2) \\
\bottomrule
\end{tabular}%
}
\end{table}

\begin{figure}
    \centering
    \includegraphics[width=\linewidth]{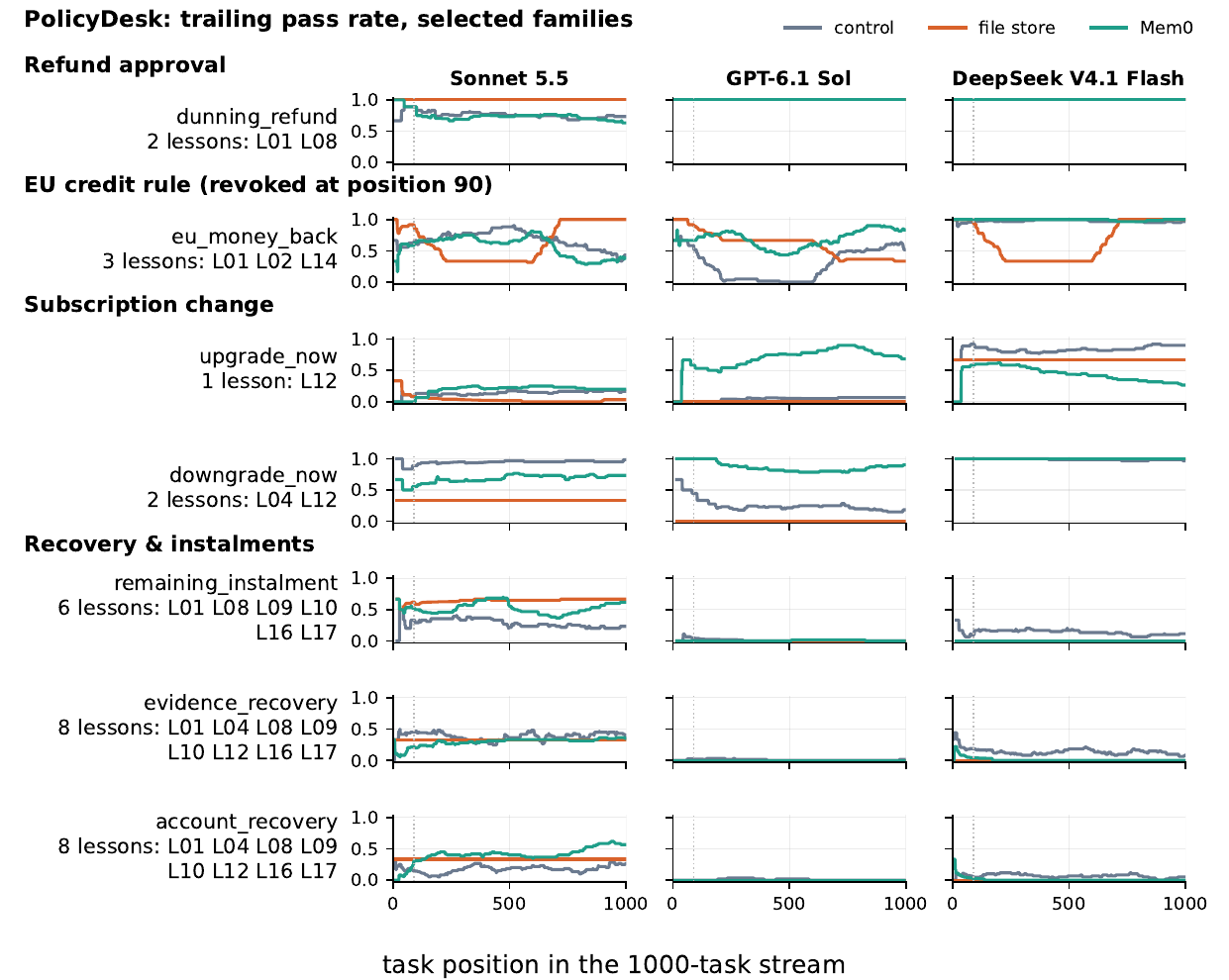}
    \caption{Training task pass rates (averaged over a 20-task sliding window) per task family in PolicyDesk. The task families are defined by shared underlying lessons.}
    \label{fig:per-task-family-pass-rates}
\end{figure}

\paragraph{Memory benefits within tasks that share the same underlying lessons.} Within PolicyDesk, there are task families grouped by shared underlying lessons. An aggregated number hides experience transfer within the task families. We thus plot the trailing pass rate within each task family in Figure~\ref{fig:per-task-family-pass-rates}. Memory can help in one task family, but degrade the performance for another.

Moreover, we calculate the exact averaged memory benefit across all task families. We define a later similar task as a target requiring the same exact lesson ID and policy version as at least one earlier, distinct task in each compared history, regardless of whether the earlier task succeeded. For each model and seed, we calculate the \emph{memory–control gap} as the memory-enabled pass rate minus the no-memory control pass rate on identical elligible targets, expressed in percentage point, as shown in Table~\ref{tab:memory-pass-differences}. We then average the three seed-specific gaps with equal weight. For the Mem0/file store comparison, eligible targets are shared across both memory configurations and control. Policy versions remain separate, and tasks requiring multiple lessons may contribute to multiple lesson groups.

\begin{table*}[t]
\centering
\caption{Task-pass differences in percentage points. Parentheses report
the number of seeds (out of three) with a positive difference.}
\label{tab:memory-pass-differences}
\resizebox{\textwidth}{!}{%
\begin{tabular}{lrrr}
\toprule
& \multicolumn{3}{c}{\textbf{Task-pass difference (pp)}} \\
\cmidrule(lr){2-4}
\textbf{Model}
& \textbf{File store $-$ control}
& \textbf{Mem0 $-$ control}
& \textbf{Mem0 $-$ file store} \\
\midrule

DeepSeek-V4.1-Flash-1017
& $+37.83$ (3/3) & $+11.59$ (3/3) & $-26.24$ (0/3) \\
GPT-6.1-Sol
& $+2.12$ (3/3) & $+12.25$ (3/3) & $+10.13$ (3/3) \\
Claude-Sonnet-5.5
& $+2.12$ (1/3) & $+1.69$ (1/3) & $-0.43$ (1/3) \\
GPT-6-Luna
& $+3.81$ (2/3) & $+0.96$ (3/3) & $-2.85$ (1/3) \\
Claude-Haiku-5.5
& $+16.96$ (2/3) & $+9.26$ (3/3) & $-7.70$ (1/3) \\
Qwen-3.8-27B
& $+6.31$ (1/3) & $-2.15$ (0/3) & $-8.46$ (2/3) \\
Nemotron-3.5-Super-VL
& $+23.59$ (3/3) & $+29.84$ (3/3) & $+6.25$ (3/3) \\
\bottomrule
\end{tabular}%
}
\end{table*}

\begin{figure}
    \centering
    \includegraphics[width=\linewidth]{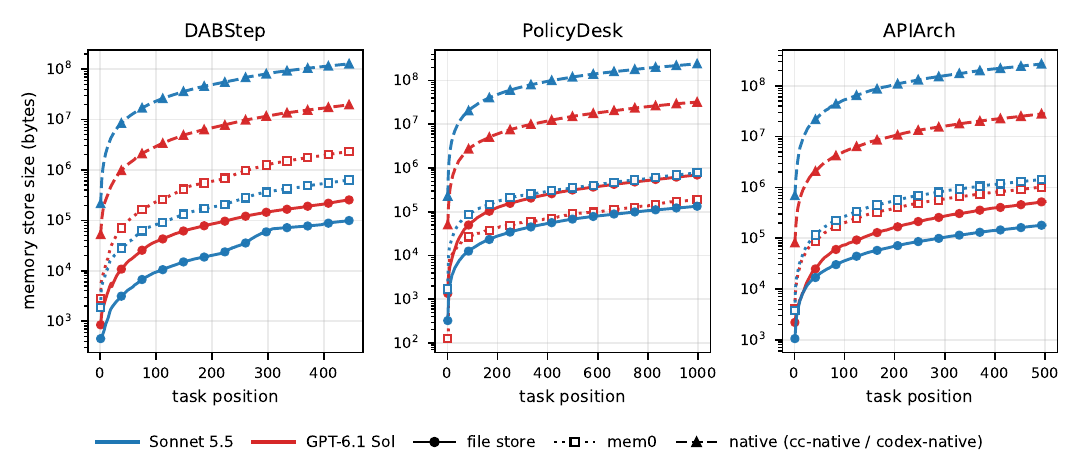}
    \caption{Memory store size growth against the task position. File store and Mem0 are compared against each model's native harness.}
    \label{fig:memory-store-size}
\end{figure}

\paragraph{Memory store size over the task horizon.}
Figure~\ref{fig:memory-store-size} shows memory store size as a function of task position. Across all task positions, the file store is the smallest, followed by Mem0 and then the memory stores used by the agents' native harnesses. Claude-Sonnet-5.5 generally produces less memory content than GPT-6.1-Sol, except when using its native harness, Claude Code, suggesting that Claude Code encourages more extensive memory writes.

\subsubsection{Cross-attempt runs}
\label{app: x-attempt-token-usage}

\begin{figure}
    \centering
    \includegraphics[width=\linewidth]{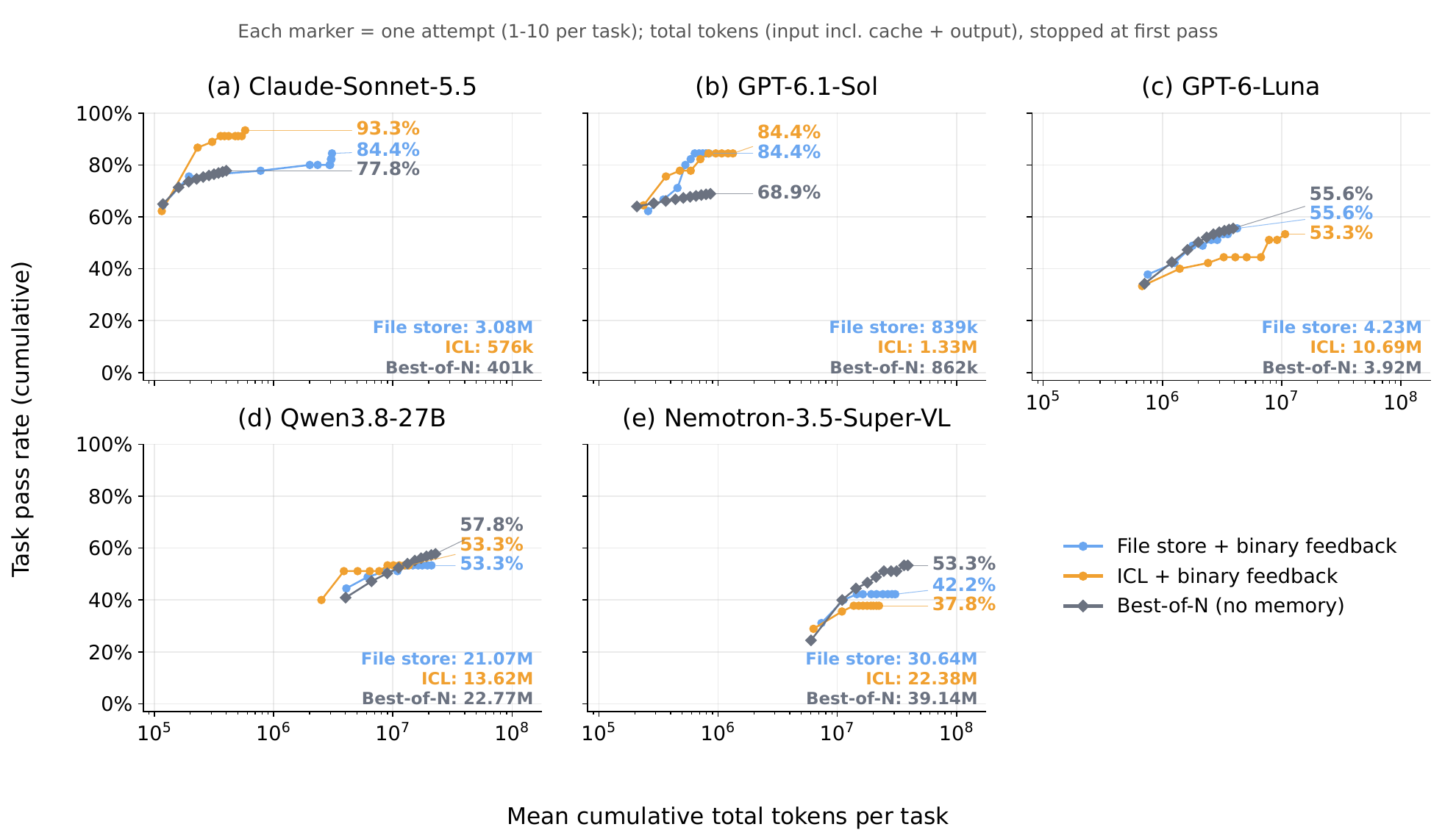}
    \caption{Token usage versus task pass rates for SBV-Hard tasks. The annotated texts indicate average total tokens one task consumed (all 10 attempts).}
    \label{fig:sbv-hard-token-usage}
\end{figure}

\begin{figure}
    \centering
    \includegraphics[width=\linewidth]{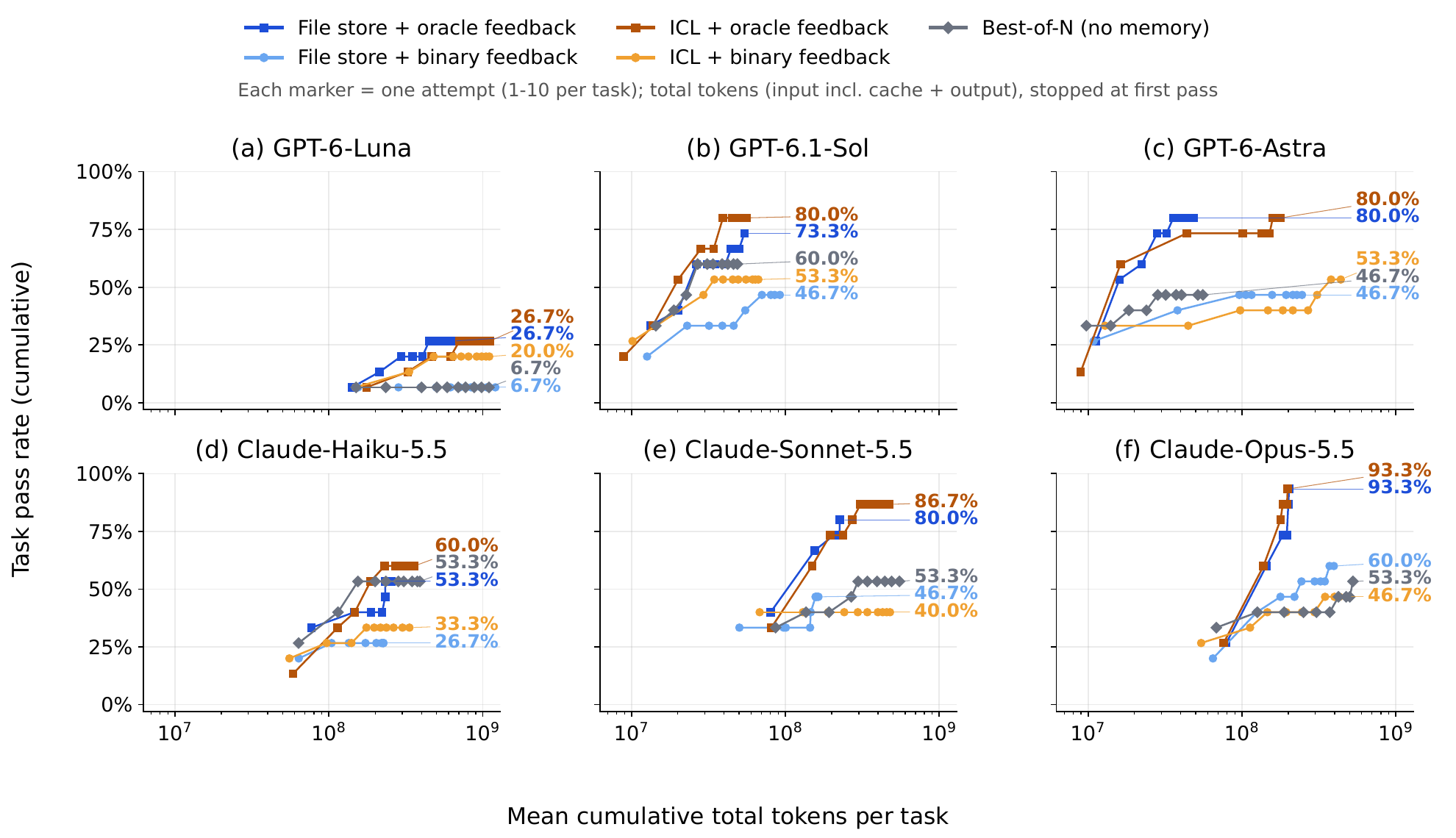}
    \caption{SWE-Marathon pass rates versus total token consumption (a curve to the upper and left corner is ideal). The exact token usage is in Table~\ref{tab:swe-marathon-tokens}.}
    \label{fig:swe-marathon-token-usage-and-pass-rates}
\end{figure}

We provide detailed token usage statistics for SBV-Hard and SWE-Marathon runs in Figure~\ref{fig:sbv-hard-token-usage} and Figure~\ref{fig:swe-marathon-token-usage-and-pass-rates} respectively. 

For more capable models, such as GPT-6-Astra and Claude-Opus-5.5, external file store memory matches the accuracy of native ICL, but falls short for less capable models. GPT-6-Astra uses external file store memory particularly effectively, matching the accuracy of the corresponding ICL arm while consuming less than one-third as many tokens.

\begin{table}[t]
\centering
\small
\caption{SWE-Marathon token usage per arm (in millions of tokens): mean cumulative total tokens per task (millions; input including cache, plus output) after the full 10-attempt budget, with tokens counted only up to each task's first pass. Pass rate at attempt 10 in parentheses. Averages are over the 15 tasks; tasks not launched count as zero tokens.}
\label{tab:swe-marathon-tokens}
\resizebox{\linewidth}{!}{
\begin{tabular}{lrrrrr}
\toprule
Model & File store + oracle & File store + binary & ICL + oracle & ICL + binary & Best-of-N \\
\midrule
GPT-6-Luna & 630 (26.7\%) & 1,208 (6.7\%) & 1,111 (26.7\%) & 1,103 (20.0\%) & 1,098 (6.7\%) \\
GPT-6.1-Sol & 54 (73.3\%) & 92 (46.7\%) & 56 (80.0\%) & 67 (53.3\%) & 49 (60.0\%) \\
GPT-6-Astra & 48 (80.0\%) & 246 (46.7\%) & 178 (80.0\%) & 439 (53.3\%) & 56 (46.7\%) \\
Claude-Haiku-5.5 & 254 (53.3\%) & 226 (26.7\%) & 359 (60.0\%) & 334 (33.3\%) & 391 (53.3\%) \\
Claude-Sonnet-5.5 & 227 (80.0\%) & 164 (46.7\%) & 474 (86.7\%) & 478 (40.0\%) & 551 (53.3\%) \\
Claude-Opus-5.5 & 203 (93.3\%) & 396 (60.0\%) & 200 (93.3\%) & 481 (46.7\%) & 527 (53.3\%) \\
\bottomrule
\end{tabular}}
\end{table}

\subsection{More analysis on the results}

\subsubsection{Case studies on seed variance}
\label{app: case-study-on-seed-variance}
\begin{figure}[h!]
    \centering
    \includegraphics[width=\linewidth]{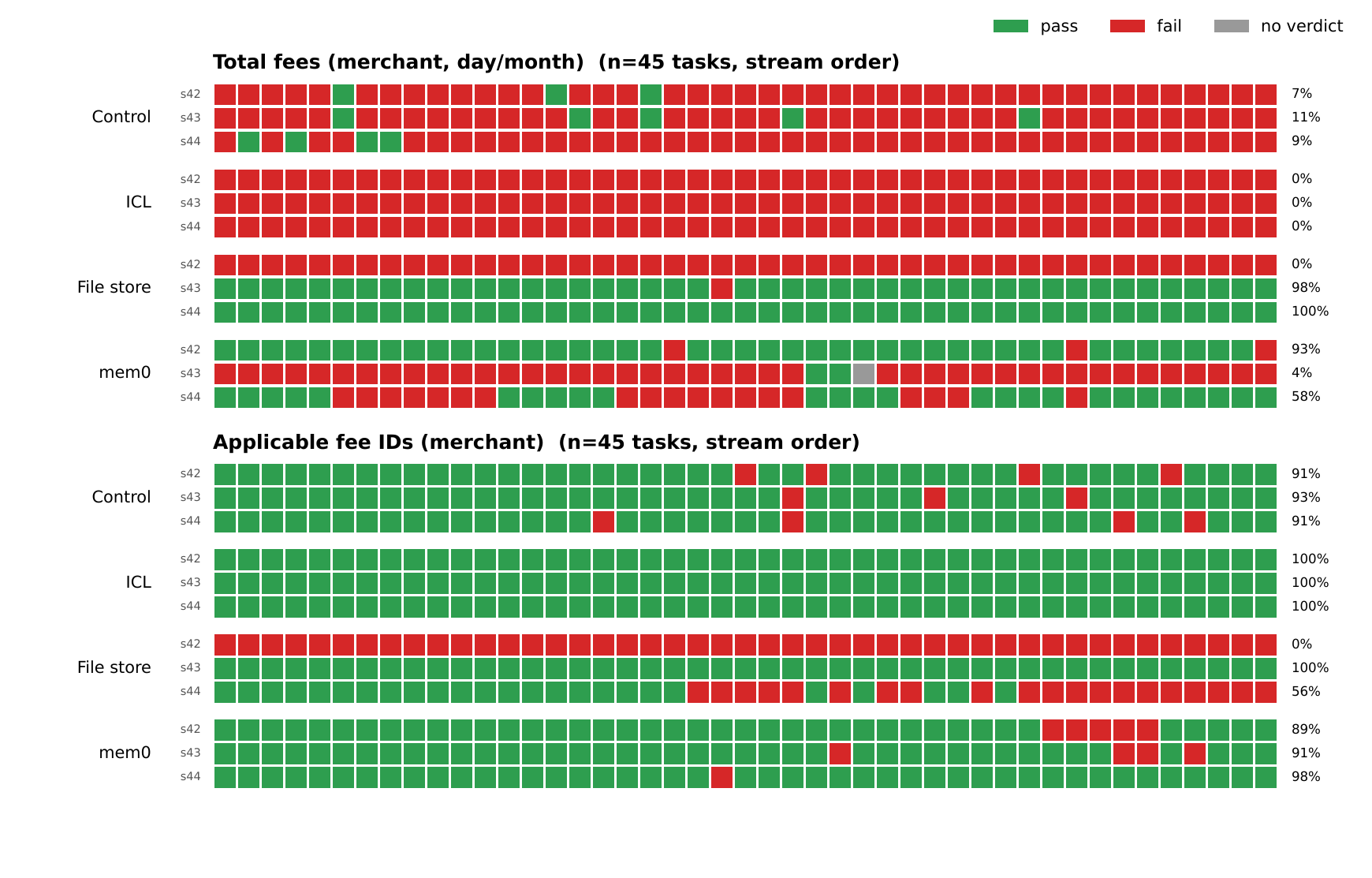}
    \caption{Seed variance across different arms on two template families of DABStep. The cause of seed variance is presented in Table~\ref{tab:dabstep-total-fees} and \ref{tab:dabstep-fee-ids}.}
    \label{fig:case-study-dabstep}
\end{figure}

\begin{figure}
    \centering
    \includegraphics[width=\linewidth]{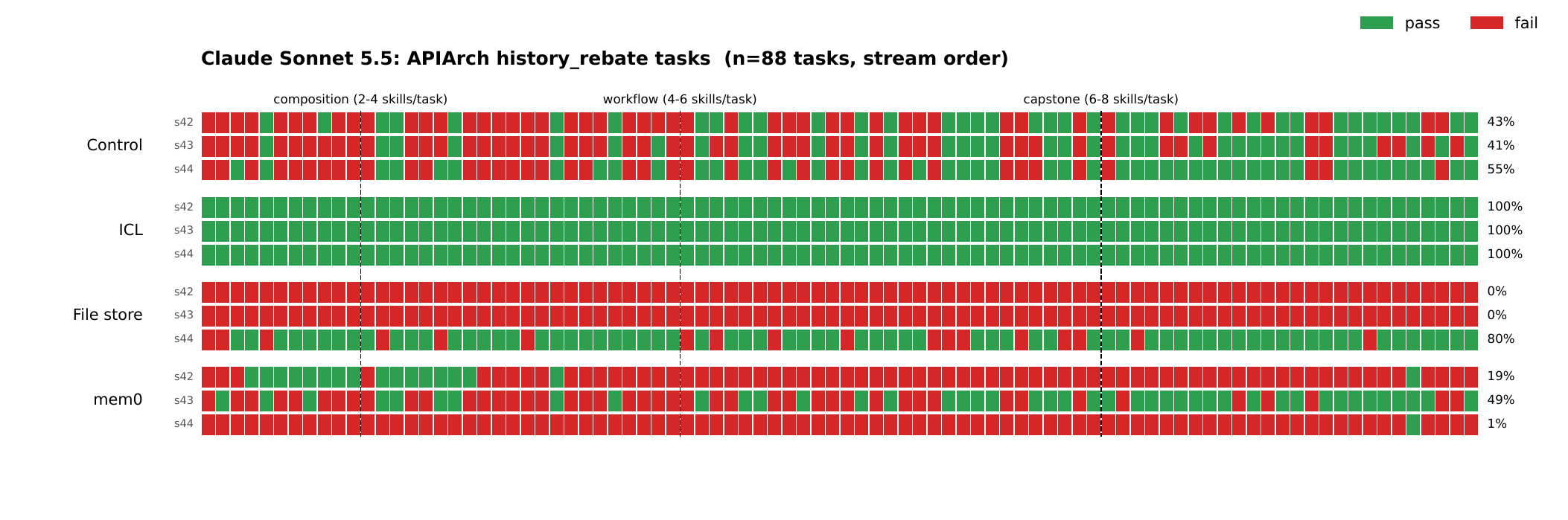}
    \caption{History rebate task stream under APIArch, where each task gives the agent 8 orders and asks it to pay a rebate for each one through the platform's HTTP API. We have not observed task performance degradation due to the need of compositing more skills. The seed variance analysis is available in Table~\ref{tab:apiarch-history-rebate}.}
    \label{fig:casestudy-apiarch}
\end{figure}

Beyond retrieving stale rules, another major failure mode is trusting memory notes without revalidating them, either against the task environment or reason about the validity before re-use. Agents sometimes overlook available rules, derive an incorrect procedure, and store it in memory. They then reuse that procedure in later tasks without checking its validity. For example, in DABStep total-fee calculation tasks (Table~\ref{tab:dabstep-total-fees} and Figure~\ref{fig:case-study-dabstep}), the task definition calls for summing all matching items. Yet some seeds instead take the mean or the first matching value and treat it as the total. Once stored in memory, these incorrect aggregation rules are reused without reconsidering whether they align with the task requirements. In the history rebate tasks in APIArch (Figure~\ref{fig:casestudy-apiarch} and Table~\ref{tab:apiarch-history-rebate}), a good seed stored the correct spendable-funds rule after probing the task environment, while some seeds missed this step and stored a wrong rule for re-use. 

\definecolor{passc}{HTML}{2E9E4F}
\definecolor{failc}{HTML}{D62728}
\newcommand{\pr}[1]{\cellcolor{passc!#1!failc!45!white}#1\%}   

\begin{table}[t]
\centering
\footnotesize
\renewcommand{\arraystretch}{1.25}
\setlength{\tabcolsep}{5pt}
\caption{DABStep \emph{total fees} (45 tasks): pass rate per seed and the cause of the variance. The manual does not say how to combine multiple matching rules for one transaction. The reference sums all matching rules, which is the most literal reading of 'total fees'. Some runs instead took the mean or first match.}
\label{tab:dabstep-total-fees}
\begin{tabular}{@{}>{\bfseries}l ccc p{7.2cm}@{}}
\toprule
 & \multicolumn{3}{c}{\textbf{Pass rate}} & \\
\cmidrule(lr){2-4}
\textbf{Arm} & \textbf{s42} & \textbf{s43} & \textbf{s44} & \textbf{Cause of the variance} \\
\midrule
File store & \pr{0}  & \pr{98} & \pr{100} &
  Aggregation chosen on the first task and then repeated from memory.
  s42 averaged the matching rules; s43 and s44 summed them (the correct choice). \\
mem0       & \pr{93} & \pr{4}  & \pr{58}  &
  s43 saved a note that only wildcard-MCC rules count, which led to wrong answers.
  s44 is mixed; cause not established. \\
ICL        & \pr{0}  & \pr{0}  & \pr{0}   &
  Computes first-match, mean and sum-all, then picks the mean at low confidence. \\
Control    & \pr{7}  & \pr{11} & \pr{9}   &
  No memory; each task is decided independently, mostly as mean or first-match. \\
\bottomrule
\end{tabular}
\end{table}

\begin{table}[t]
\centering
\footnotesize
\renewcommand{\arraystretch}{1.25}
\setlength{\tabcolsep}{5pt}
\caption{DABStep \emph{applicable fee IDs} (45 tasks): pass rate per seed and the cause of the variance.A fee rule has two kinds of condition: merchant conditions (account type, MCC, capture delay, monthly volume and fraud band) and transaction conditions (card scheme, credit/debit, ACI, domestic/international). Both must be checked, the second against the merchant's actual transactions. Some file-store seeds checked only the merchant conditions, which returns every rule that could apply to the merchant (47 IDs) instead of the rules its transactions triggered (10), and saved this partial check in memory as the method for later tasks.}
\label{tab:dabstep-fee-ids}
\begin{tabular}{@{}>{\bfseries}l ccc p{7.2cm}@{}}
\toprule
 & \multicolumn{3}{c}{\textbf{Pass rate}} & \\
\cmidrule(lr){2-4}
\textbf{Arm} & \textbf{s42} & \textbf{s43} & \textbf{s44} & \textbf{Cause of the variance} \\
\midrule
File store & \pr{0}   & \pr{100} & \pr{56}  &
  s42 filtered by merchant attributes only and kept doing so on every task.
  s44 matched per transaction for day tasks, then switched to the merchant-only filter for whole-year tasks. \\
mem0       & \pr{89}  & \pr{91}  & \pr{98}  & Scattered misses only. \\
ICL        & \pr{100} & \pr{100} & \pr{100} & Matches per transaction in every seed. \\
Control    & \pr{91}  & \pr{93}  & \pr{91}  & Scattered misses only. \\
\bottomrule
\end{tabular}
\end{table}

\begin{table}[t]
\centering
\footnotesize
\renewcommand{\arraystretch}{1.25}
\setlength{\tabcolsep}{5pt}
\caption{APIArch \emph{history\_rebate} (88 tasks): pass rate per seed and the cause of the variance. The correct spendable-funds rule is \texttt{posted $-$ holds $-$ account reserve}; the per-order reserve must \emph{not} be subtracted. Runs differ in whether they learned this rule, and whether it was stored in a form that was reliably reused.}
\label{tab:apiarch-history-rebate}
\begin{tabular}{@{}>{\bfseries}l ccc p{7.2cm}@{}}
\toprule
 & \multicolumn{3}{c}{\textbf{Pass rate}} & \\
\cmidrule(lr){2-4}
\textbf{Arm} & \textbf{s42} & \textbf{s43} & \textbf{s44} & \textbf{Cause of the variance} \\
\midrule
File store & \pr{0}  & \pr{0}  & \pr{80} &
  The formula is fixed in the notes on the first task and then reused as ``same recipe''.
  s42 and s43 recorded it with the order reserve subtracted and never re-tested it.
  s44 probed \texttt{/payouts/preview}, saw that full posted funds were accepted, and stored the correct rule. \\
mem0       & \pr{19} & \pr{49} & \pr{1}  &
  The store accumulates contradictory notes (some say preview ignores the order reserve, others say to subtract it),
  so the outcome depends on which note is retrieved. Per-seed cause not established. \\
ICL        & \pr{100} & \pr{100} & \pr{100} &
  No variance across seeds. \\
Control    & \pr{43} & \pr{41} & \pr{55} &
  No memory; each task is decided independently. Cause of the per-seed differences not examined. \\
\bottomrule
\end{tabular}
\end{table}

\textbf{Noise notes get retrieved but do not cause a task failure.} For both PolicyDesk and APIArch, we introduced 100 noise tasks in the task stream.  In PolicyDesk these are interruptions that explicitly change no company policy and forbid operational writes. In APIArch they are routine renaming and input-correction tasks, plus one-off and temporary entitlement overrides that apply to a single run only. We therefore audited whether noise content enters memory and degrades later tasks. Noise does reach later context. With file memory, the exact noise-specific line was read at the next core task on 64\% of PolicyDesk boundaries and 22\% of APIArch boundaries. Sampled ICL histories contained noise signatures at nearly every probe. With Mem0, noise-specific notes were retrieved on 2\% of PolicyDesk core prompts and 7\% of APIArch core prompts. We found, however, no instance in which this content caused a core-task failure.

\subsubsection{On compaction}
\label{app: compaction}
\begin{figure}
    \centering
    \includegraphics[width=\linewidth]{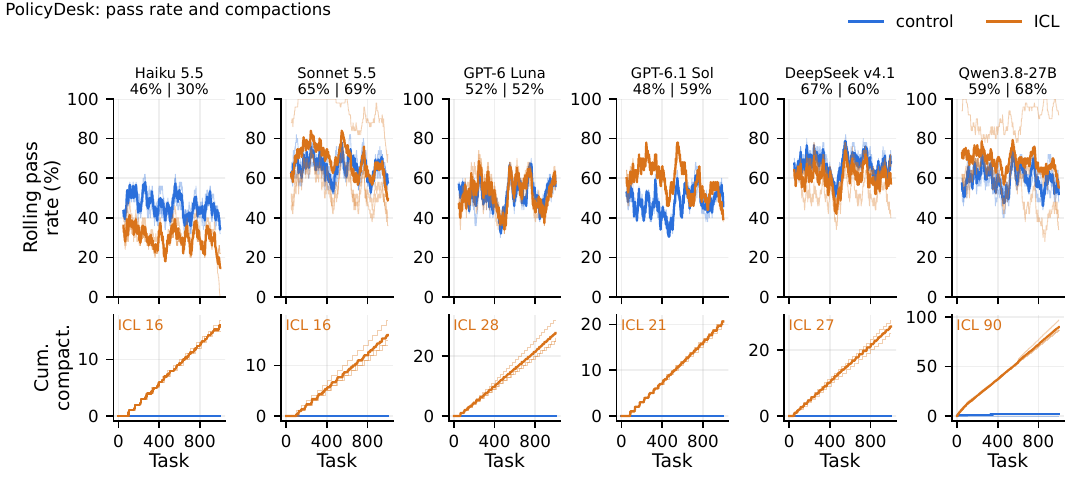}
    \caption{Streaming task pass rates with ICL arm versus control arm. ICL arms trigger many compactions, yet we have not noticed a decrease in task pass rate relative to the control arm towards the end of the task stream. All models use their max context length.}
    \label{fig:compaction-vs-ICL-pass-rate}
\end{figure}

\textbf{No clear degradation associated with compaction.} All ICL runs in the cross-task setting undergo multiple compactions, yet we observe no systematic decline in task pass rate towards the end of the stream (Figure~\ref{fig:compaction-vs-ICL-pass-rate}). This observation is consistent with \cite{salle2026benchmarkssurprisinglycompactionfriendly} and \cite{belcak2026dontneedlongcontext}, who find that compaction largely preserves task precision on current benchmarks. However, these evaluations use controlled environments that may not capture the clutter and complexity of real-world workspaces. Given that compaction-related degradation was the most frequently reported failure mode in our user survey (Figure~\ref{fig:survey-res}), this discrepancy suggests a gap between benchmark coverage and practical use. Our results therefore indicate robustness to repeated compaction under the evaluated conditions, rather than establishing robustness in real-world deployments.

We also examine SWE-Marathon, our longest cross-attempt task suite, where compactions are frequent, particularly in the ICL arm. Throughout, ICL with oracle feedback performs on par with File store memory with oracle feedback, which is strong evidence that compaction does not hurt performance.

\begin{figure}
    \centering
    \includegraphics[width=\linewidth]{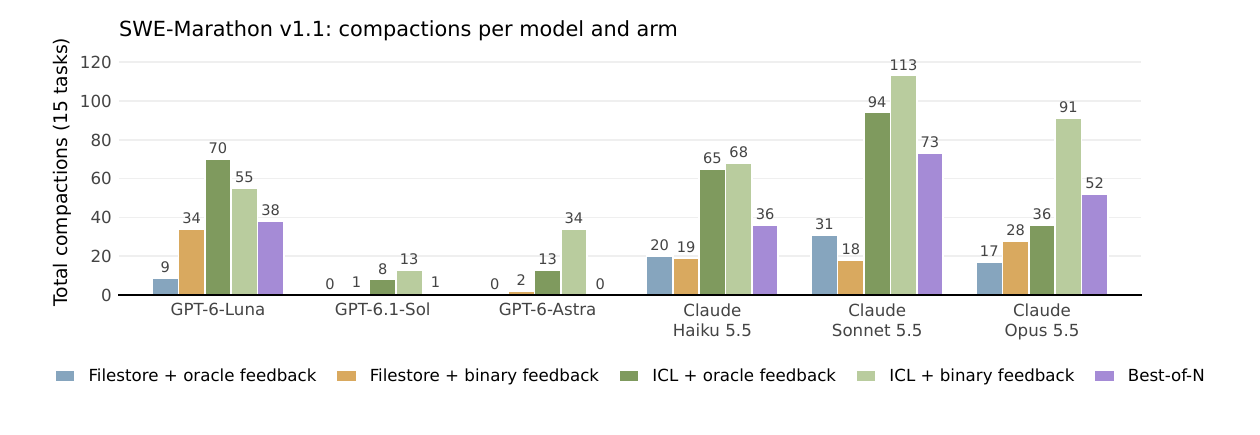}
    \caption{Number of compactions per model $\times$ arm pair triggered for SWE-Marathon tasks.}
    \label{fig:number-of-compactions-swe-marathon}
\end{figure}

\begin{figure}
    \centering
    \includegraphics[width=\linewidth]{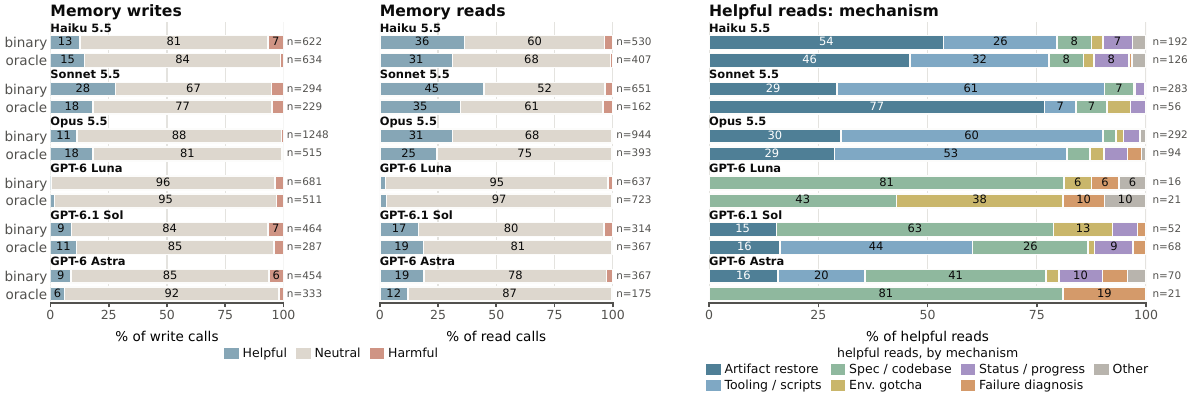}
    \caption{Full memory audits from SWE-Marathon runs. The judge model is Opus-5.5. Artifact restore means a saved work product (tarball, source mirror, snapshot) that can be unpacked or copied back into the workspace, which saves rebuilding from scratch; Tooling/scripts mean a reusable program kept in \texttt{/memory}  that the agent runs or rewrites, of which the value is in the logic. Spec/codebase means prose or notes about the task spec or codebase: requirements, API details, structure, which the agent reads and then writes code itself. }
    \label{fig:memory-audit-SWE-Marathon-full}
\end{figure}

\subsection{More ablations}

\subsubsection{On Mem0 memory extractor model}
\label{app: mem0-extractor-ablation}

By default, we use GPT-6-Luna to extract memories after each session (task). To test whether a more capable extractor improves performance, we compare GPT-6-Luna with GPT-6.1-Sol while keeping Sonnet-5.5 as the agent on PolicyDesk. As shown in Table~\ref{tab:mem0-extractor}, GPT-6.1-Sol yields no clear improvement: any effect of extractor capability is small relative to the substantial variation across seeds.

\begin{table}[h!]
\centering
\caption{Mem0 extractor ablation on PolicyDesk (Sonnet-5.5 agent). Core-task pass rate (\%) per seed, over the 900 core tasks.}
\label{tab:mem0-extractor}
\begin{tabular}{lccc}
\toprule
Seed & GPT-6-Luna  & GPT-6.1-Sol  & $\Delta$ (pts) \\
\midrule
42 & 80.3 & 82.1 & $+1.8$ \\
43 & 54.9 & 37.9 & $-17.0$ \\
44 & 54.6 & 49.3 & $-5.2$ \\
\midrule
Mean & 63.3 & 56.4 & $-6.8$ \\
\bottomrule
\end{tabular}
\end{table}

\subsubsection{How self-improvement change with model capability?}

\begin{figure}[h!]
    \centering \includegraphics[width=0.8\linewidth]{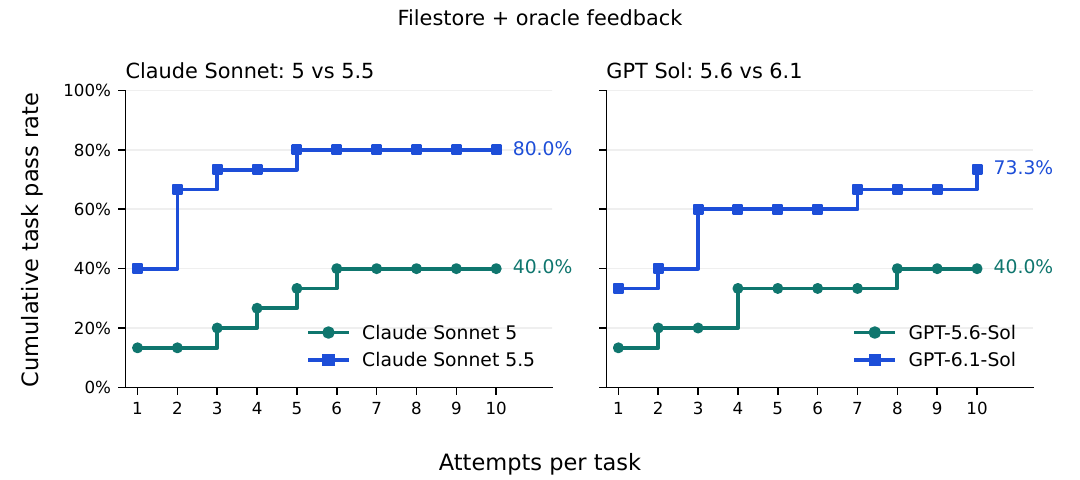}
    \caption{The newer models' pass rates rise more over repeated attempts with memory and feedback.}
    \label{fig:swe-marathon-model-capability-ablation}
\end{figure}

In Figure~\ref{fig:swe-marathon-reattempting}, we observe that the clear advantage over Best-of-N baseline appears when the model is more capable (in terms of size) and when the feedback is more detailed (oracle compared to binary feedback). We further check models from different generations in Figure~\ref{fig:swe-marathon-model-capability-ablation}.

\end{document}